%% file: main.tex
\pdfoutput=1
\documentclass[10pt,twocolumn,letterpaper]{article}

\usepackage[letterpaper,textwidth=6.875in,textheight=8.875in,columnsep=0.3125in,top=1in,hcentering]{geometry}
\usepackage[T1]{fontenc}
\usepackage{times}
\usepackage{microtype}
\usepackage[dvipsnames]{xcolor}
\usepackage{graphicx}
\usepackage{amsmath,amssymb}
\usepackage{booktabs}
\usepackage{multirow}
\usepackage[numbers,sort&compress]{natbib}
\usepackage[format=plain,labelformat=simple,labelsep=period,font=small]{caption}
\usepackage[font=footnotesize,skip=3pt,subrefformat=parens]{subcaption}
\usepackage[shortlabels,inline]{enumitem}
\usepackage{xspace}
\usepackage[hyphens]{url}

\makeatletter
\DeclareRobustCommand\onedot{\futurelet\@let@token\@onedot}
\def\@onedot{\ifx\@let@token.\else.\null\fi\xspace}
\def\eg{\emph{e.g}\onedot} 
\def\ie{\emph{i.e}\onedot}

\def\etal{\emph{et al}\onedot}
\providecommand\@LN@col[1]{}
\providecommand\@LN[2]{}
\makeatother

\renewenvironment{abstract}{%
  \centerline{\large\bfseries Abstract}%
  \vspace*{12pt}\noindent\itshape\ignorespaces
}{\par\vspace*{12pt}}

\input{preamble}
\makeatletter
\renewcommand\section{\@startsection{section}{1}{\z@}{-2.4ex}{1.2ex}{\normalfont\Large\bfseries}}
\renewcommand\subsection{\@startsection{subsection}{2}{\z@}{-2ex}{0.9ex}{\normalfont\large\bfseries}}
\makeatother

\definecolor{linkblue}{rgb}{0.21,0.49,0.74}
\usepackage[breaklinks,colorlinks,allcolors=linkblue]{hyperref}
\usepackage[capitalize]{cleveref}

\title{\textbf{SlotWorld:\\A Fast Object-Centric World Model for Robot Learning}}

\author{
  Liangguang Zhou\textsuperscript{1,2,*} \quad Charles Cheng Ji\textsuperscript{1,*} \quad Tianxing Zhou\textsuperscript{1,2} \\
  Lerrel Pinto\textsuperscript{1} \quad Nicklas Hansen\textsuperscript{1,\dag} \quad Irmak Guzey\textsuperscript{1,\dag} \\[0.6ex]
  \textsuperscript{1}New York University \quad \textsuperscript{2}Tsinghua University \\[0.6ex]
  {\small \textsuperscript{*}Equal contribution. \textsuperscript{\dag}Equal advising.}
}

\date{}

\begin{document}
\input{figures/teaser_fig}

\input{sec/0_abstract}

\vspace{-1.2ex}
{\centering\small Project page, code, and videos: \url{https://slotworld.github.io/}\par}
\vspace{1.5ex}

\input{sec/1_intro}
\input{sec/2_related}
\input{sec/3_method}
\input{sec/4_experiments}
\input{sec/5_conclusion}

\section*{Acknowledgements}
We thank Gaoyue Zhou, Sherry Yang, Yunzhe Zhang, Jeff Cui, and Alex Jiang for valuable discussions and feedback.

This work was supported by grants from LG, Qualcomm, Honda, Microsoft, NSF award 2339096, ONR award N00014-22-1-2773
and Institute of Information \& Communications Technology Planning \& Evaluation (IITP) with a grant funded by the
Ministry of Science and ICT (MSIT) of the Republic of Korea in connection with the Global AI Frontier Lab International
Collaborative Research Agreement (No.~RS-2024-00469482 \& RS-2024-00509279). \mbox{Lerrel} \mbox{Pinto} is supported by the Sloan,
Packard, and CIFAR Fellowships.

{
  \small
  \bibliographystyle{ieeenat_fullname}
  \bibliography{main}
}

\clearpage
\appendix
\input{sec/appendix}

\end{document}

%% file: figures/teaser_fig.tex
\twocolumn[{%
\renewcommand\twocolumn[1][]{#1}%
\maketitle
\begin{center}
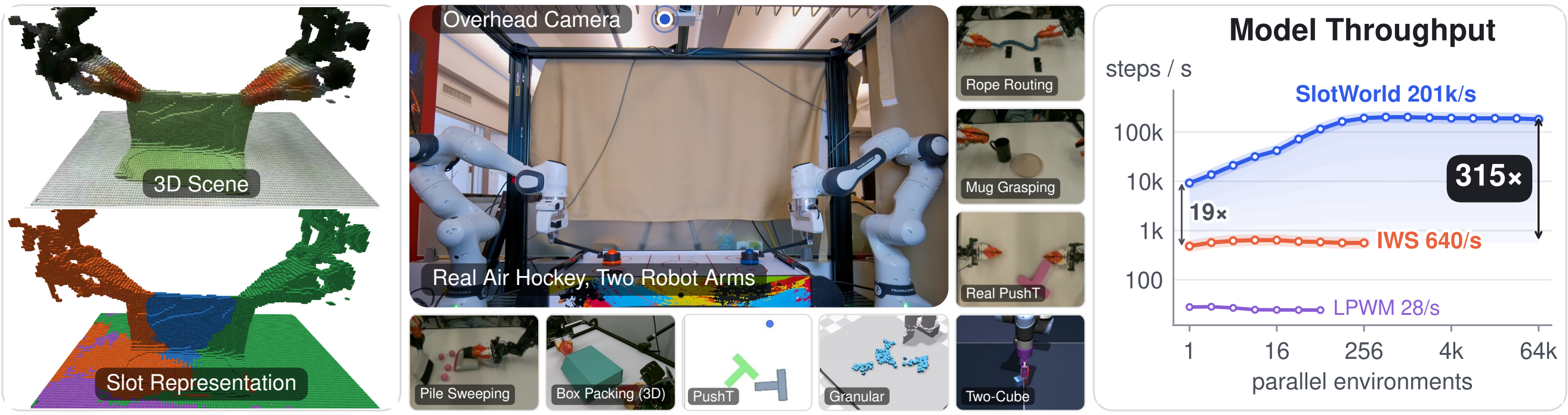

  \vspace{-1.45em}
  \resizebox{\linewidth}{!}{\input{figures/teaser_tikz}}%
  \vspace{-0.25in}
  \captionof{figure}{\textbf{\method} represents a scene by a few learned object slots. \emph{(Left)} A 3D scene of a cloth held by two robot arms, fused from RGB-D cameras into voxels (top), and its learned division into object slots (bottom). \emph{(Middle)} Real air hockey with two robot arms, played by policies trained entirely inside \method. Small tiles: other tasks we evaluate (\cref{fig:eval_overview}). \emph{(Right)} Throughput of the dynamics alone on one RTX~5090 against the number of parallel environments, each model in its fastest configuration (reduced precision, compiled kernels; LPWM as released). Arrows mark the speedup over IWS~\cite{wang2026iws} with one environment and at the peak.}

  \label{fig:teaser}\label{fig:throughput}%
\end{center}%
}]

%% file: figures/teaser_tikz.tex
\begin{tikzpicture}[font=\small, line width=0.7pt]
\definecolor{ink}{RGB}{30,36,48}  \definecolor{acc}{RGB}{40,88,200}
\tikzset{pill/.style={font=\scriptsize\sffamily, text=white, fill=black, fill opacity=0.55, text opacity=1, rounded corners=3pt, inner xsep=3.6pt, inner ysep=2pt},
         tpill/.style={font=\fontsize{4.6}{4.6}\sffamily\selectfont, text=white, fill=black, fill opacity=0.55, text opacity=1, rounded corners=1.4pt, inner xsep=1.6pt, inner ysep=1.1pt},
         frame/.style={draw=black!14, line width=0.6pt, rounded corners=6pt}}
\def\hh{2.30}\def\gap{0.10}\def\g{0.08}

\pgfmathsetmacro\ih{\hh-0.05}\pgfmathsetmacro\iw{\ih*1870/944}
\pgfmathsetmacro\lw{\iw+0.06}
\path[fill=white, frame] (0,-\hh) rectangle (\lw,\hh);
\node[inner sep=0pt, anchor=south] at (\lw/2,0.01) {\includegraphics[width=\iw cm,height=\ih cm]{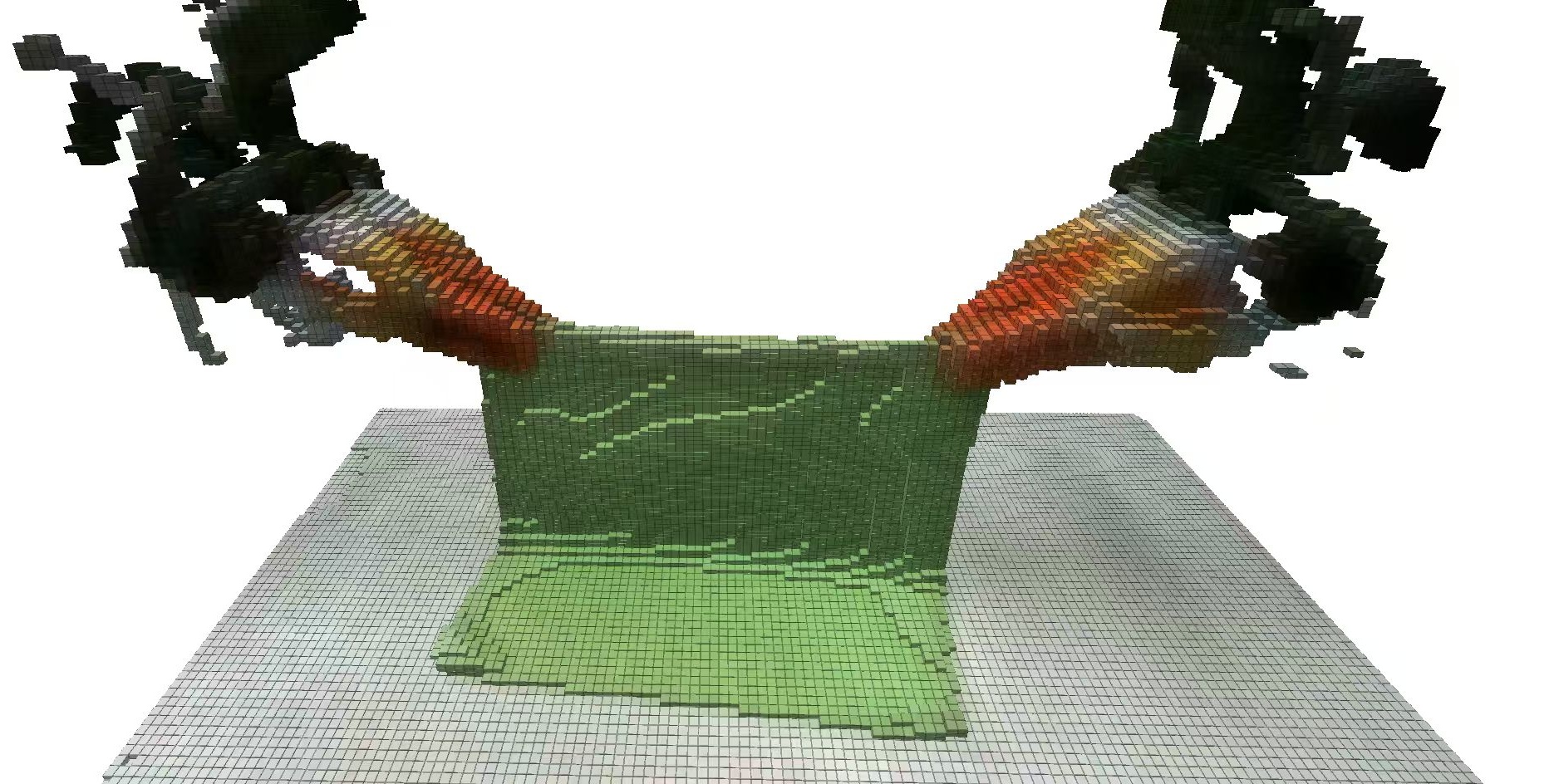}};
\node[inner sep=0pt, anchor=north] at (\lw/2,-0.01) {\includegraphics[width=\iw cm,height=\ih cm]{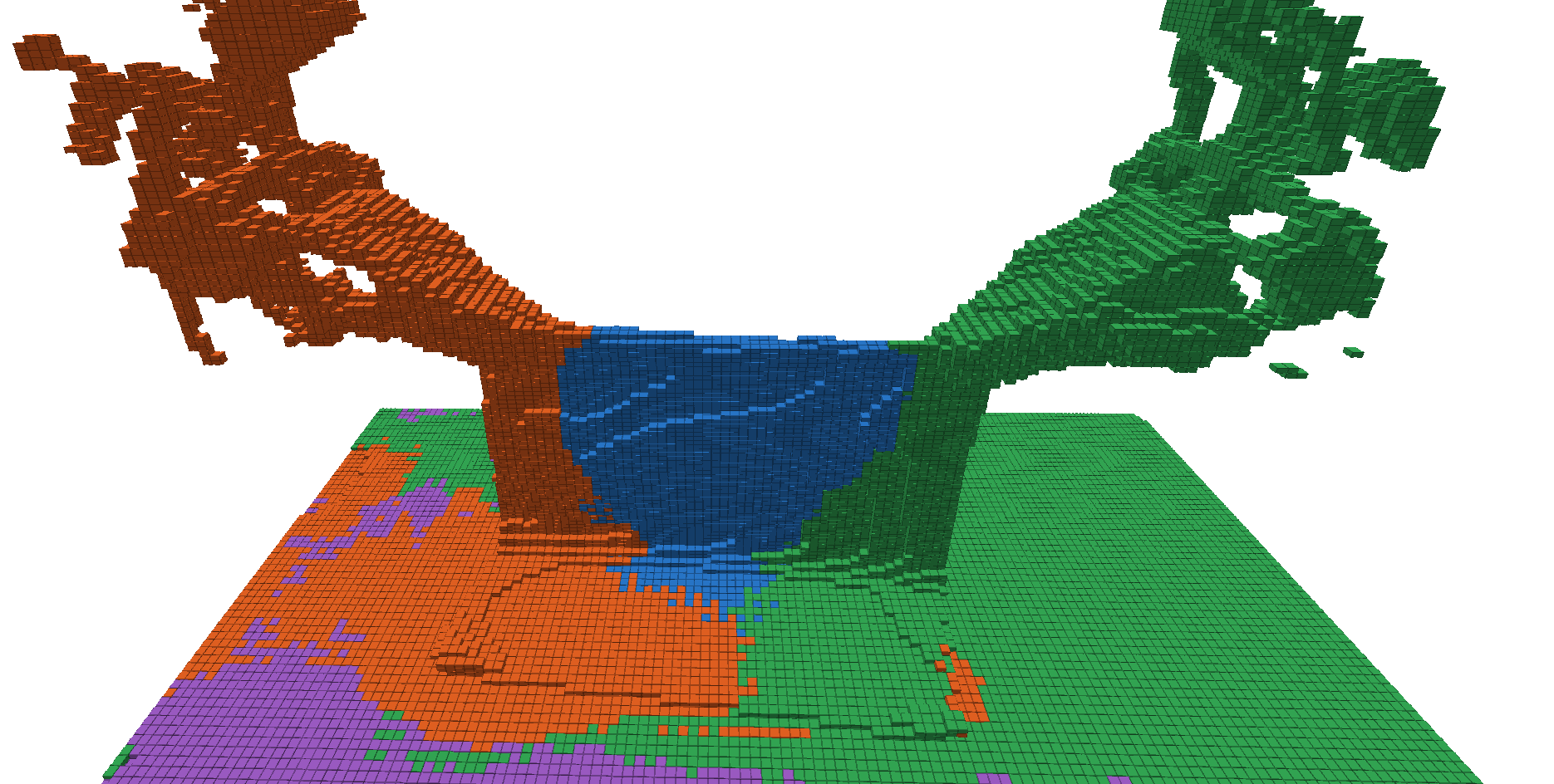}};
\draw[black!12, line width=0.4pt] (0.25,0) -- (\lw-0.25,0);
\node[pill, anchor=south] at (\lw/2,0.10) {3D Scene};
\node[pill, anchor=south] at (\lw/2,-\hh+0.10) {Slot Representation};

\pgfmathsetmacro\gh{2*\hh-0.16}
\def\rw{5.36}
\pgfmathsetmacro\mx{\lw+\gap}\pgfmathsetmacro\M{17.74-\rw-\gap-\mx}
\pgfmathsetmacro\tw{(\M-4*\g)/5}
\pgfmathsetmacro\th{(2*\hh-3*\g)/4}
\pgfmathsetmacro\hw{4*\tw+3*\g}\pgfmathsetmacro\hph{3*\th+2*\g}\pgfmathsetmacro\hb{\hh-\hph}
\begin{scope}\clip[rounded corners=6pt] (\mx,\hb) rectangle (\mx+\hw,\hh);
  \node[inner sep=0pt] at (\mx+\hw/2,{(\hb+\hh)/2}) {\includegraphics[width=\hw cm,height=\hph cm]{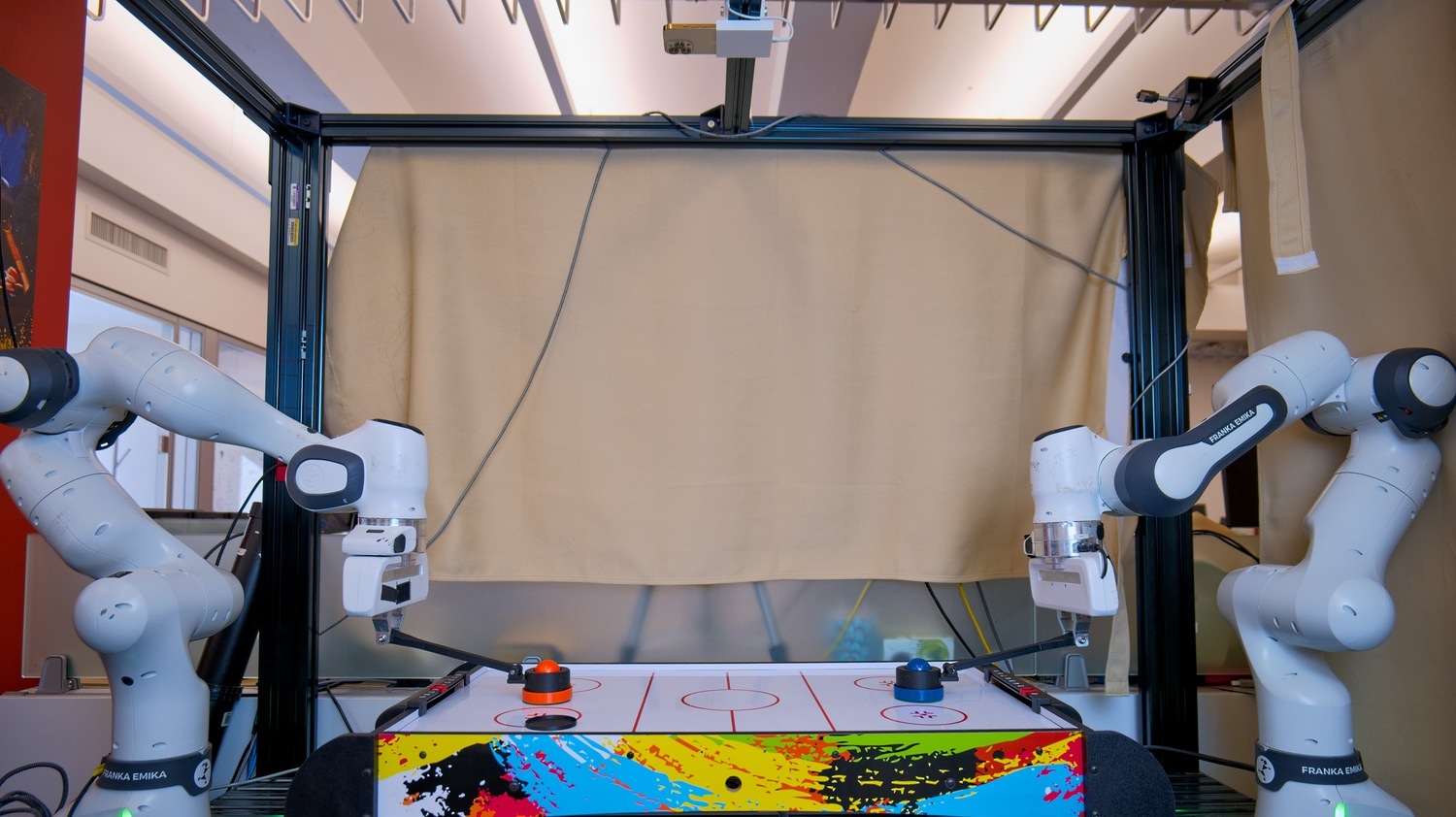}};\end{scope}
\coordinate (cam) at ({\mx+0.474*\hw},{\hh-0.0463*\hph});
\fill[white] (cam) circle (2.6pt); \fill[acc] (cam) circle (1.7pt);
\draw[acc, line width=0.6pt, opacity=0.55] (cam) circle (4.2pt);
\node[pill, anchor=east] at ($(cam)+(-0.36,0)$) {Overhead Camera};
\node[pill, anchor=south west] at (\mx+0.12,\hb+0.12) {Real Air Hockey, Two Robot Arms};
\newcommand{\task}[4]{%
  \pgfmathsetmacro\tx{\mx+#1*(\tw+\g)}\pgfmathsetmacro\ty{\hh-#2*(\th+\g)}
  \begin{scope}\clip[rounded corners=2.5pt] (\tx,\ty-\th) rectangle (\tx+\tw,\ty);
    \node[inner sep=0pt, anchor=north west] at (\tx,\ty) {\includegraphics[width=\tw cm,height=\th cm]{figures/teaser/img/tasks/#3}};\end{scope}
  \draw[black!14, line width=0.4pt, rounded corners=2.5pt] (\tx,\ty-\th) rectangle (\tx+\tw,\ty);
  \node[tpill, anchor=south west] at (\tx+0.05,\ty-\th+0.05) {#4};}
\task{4}{0}{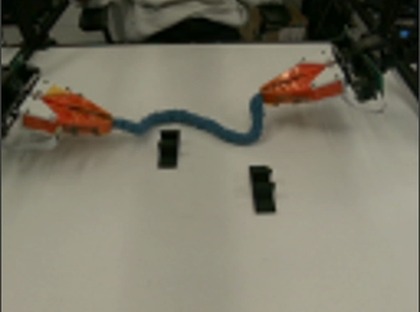}{Rope Routing}   \task{4}{1}{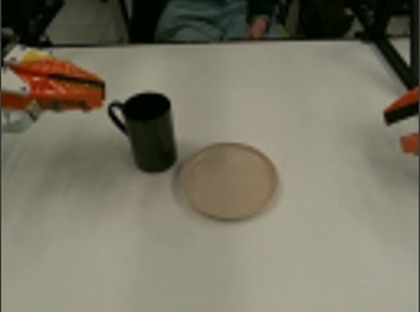}{Mug Grasping}   \task{4}{2}{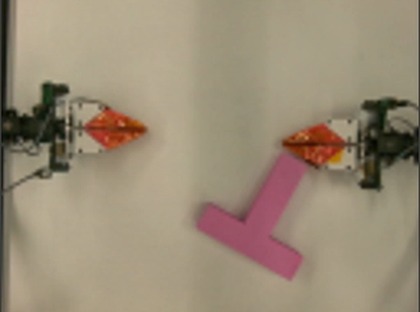}{Real PushT}
\task{0}{3}{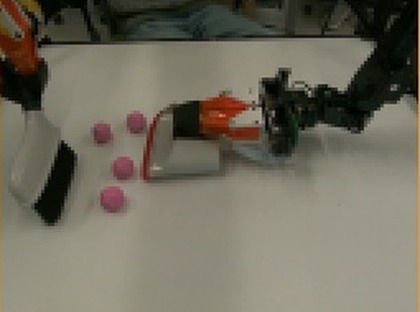}{Pile Sweeping} \task{1}{3}{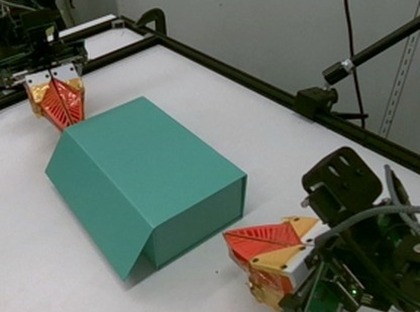}{Box Packing (3D)} \task{2}{3}{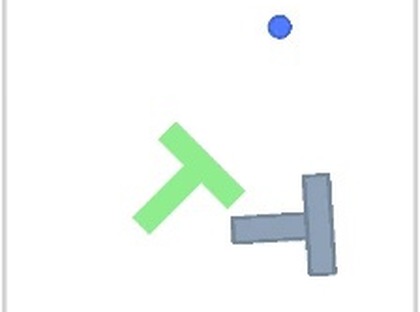}{PushT}
\task{3}{3}{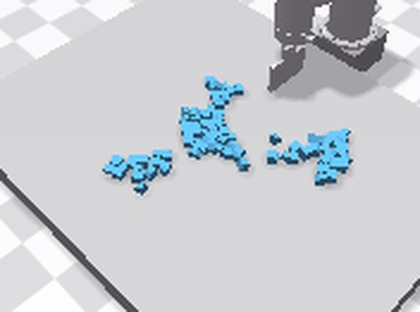}{Granular} \task{4}{3}{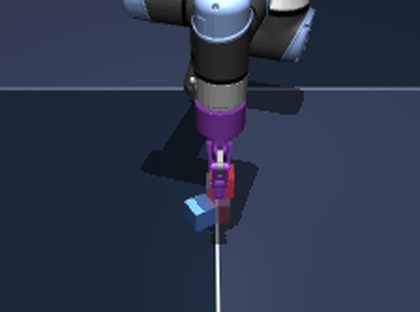}{Two-Cube}

\pgfmathsetmacro\rx{17.74-\rw}
\path[fill=white, frame] (\rx,-\hh) rectangle (17.74,\hh);
\node[inner sep=0pt] at ({(\rx+17.74)/2},0) {\includegraphics[height=\gh cm]{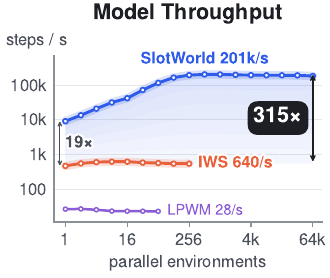}};

\pgfresetboundingbox
\path[use as bounding box] (-0.02,-\hh-0.42) rectangle (17.76,\hh+0.015);
\end{tikzpicture}

%% file: sec/0_abstract.tex
\begin{abstract}
World models let robots plan and learn policies without costly trials on real hardware. Existing world models typically learn dynamics on top of a frozen visual representation that was never trained to be predictable, and are either too slow for policy learning or inaccurate over long horizons. We present \method, a world model that represents every frame with a few object slots and learns them jointly with their action-conditioned dynamics, predicting hundreds of steps from a single frame. This small object-centric state makes its rollouts up to two orders of magnitude faster than prior world models, fast enough to run as a real-time interactive simulator on a consumer GPU.
\method predicts long rollouts of real bimanual manipulation and dynamics more accurately than prior world models, and makes reinforcement learning in imagination practical. An air hockey policy trained inside \method in 29s beats one trained for over 15 hours inside a state-of-the-art video world model. \method also supports planning and behavior cloning, and renders 3D scenes better than a recent 3D world model.
\end{abstract}

%% file: sec/1_intro.tex
\section{Introduction}

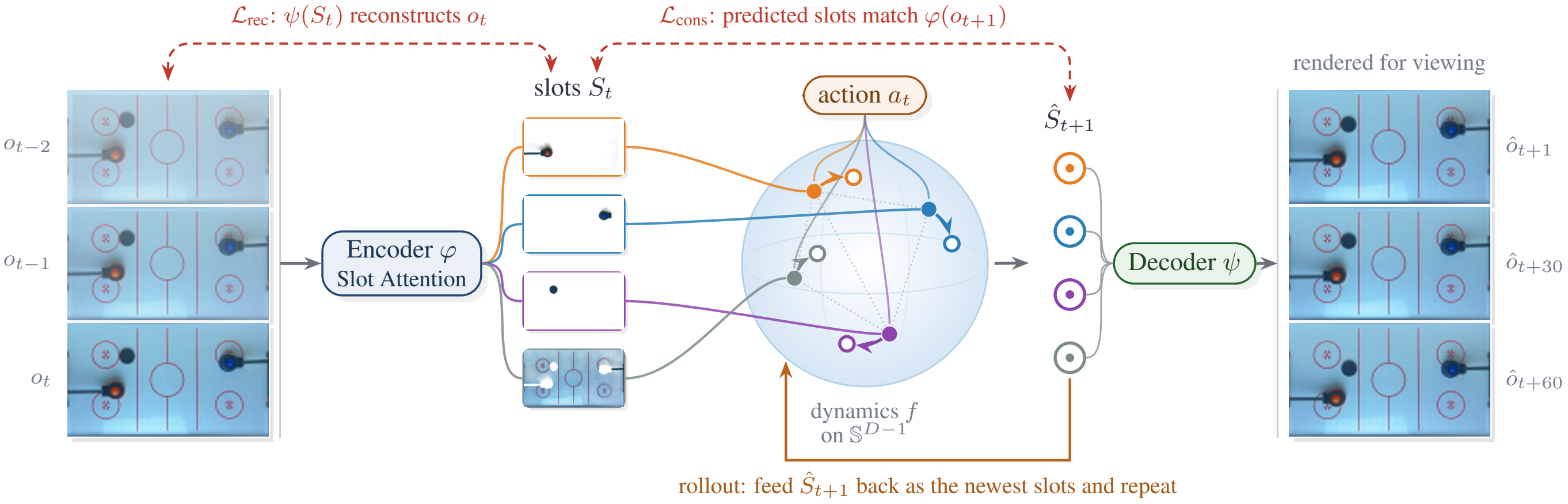
\begin{figure*}[t]
  \centering
  \resizebox{\linewidth}{!}{\input{figures/overview_tikz}}
  \caption{\textbf{Overview of \method.} The encoder $\varphi$ maps each frame to $N$ slots on the unit hypersphere; on real air hockey, shown here, they bind to the two mallets, the puck, and the table. The dynamics model $f$ predicts the next slots from the recent ones: the action reaches each slot through its own scale and shift, the slots interact through attention (dotted), and each prediction is a residual step projected back onto the sphere. Feeding predictions back rolls a single frame out into a long video, rendered by the decoder $\psi$. Training reconstructs every frame from its own slots ($\mathcal{L}_\text{rec}$) and matches predicted slots to the encoded slots of the next frame ($\mathcal{L}_\text{cons}$).}
  \label{fig:overview}
\end{figure*}

\label{sec:intro}
Training robot policies on real hardware is slow, expensive, and potentially unsafe. A physics simulator circumvents these issues but in turn often suffers from a reality gap despite substantial modeling and calibration for every new scene. A world model~\cite{ha2018worldmodels} offers an alternative by learning environment dynamics directly from recorded robot data, without the need for human labor or domain knowledge. Given recent observations and a sequence of actions, a world model predicts what happens next, allowing an agent to plan by comparing imagined futures~\cite{hafner2019planet,schrittwieser2020muzero,hansen2022tdmpc,hansen2024tdmpc2} or to learn a policy entirely in imagination~\cite{janner2019mbpo,kaiser2020simple,hafner2020dreamer,hafner2025training,micheli2023iris,alonso2024diamond}. For this, a world model's predictions must remain accurate over hundreds of steps as their outputs are repeatedly fed back as inputs. Additionally, these models must also be fast, as planning can require thousands of imagined steps per decision, and reinforcement learning (RL) similarly often requires millions of steps to learn a policy.

Building a fast, accurate world model requires a strong latent representation. Many existing approaches, from large generative models~\cite{yang2024unisim,bruce2024genie,nvidia2025cosmos} to small task-specific models~\cite{wang2026iws}, learn dynamics on top of frozen visual representations. They either first train an autoencoder and then predict its spatial latent features~\cite{wang2026iws,hafner2025training}, or predict hundreds of patch features per frame from a pretrained encoder~\cite{zhou2024dinowm,oquab2024dinov2}. While freezing the representation keeps training sample efficient, the representation is never adapted for dynamics modeling, which can cause temporal inconsistencies, and predicting a dense set of spatial features at every step can make rollouts prohibitively slow. In contrast, jointly learned latent models~\cite{maes2026lewm,hansen2024tdmpc2} let dynamics modeling actively shape the representation, and object-centric models~\cite{wu2023slotformer,daniel2026lpwm} introduce explicit scene entities while keeping the representation compact. Building on these directions, we show that learning a compact set of object slots jointly with their dynamics yields a world model that is accurate over long horizons and fast enough to train robot policies in \emph{seconds} on a single GPU.

We introduce \method, an object-centric world model built around a simple observation: manipulation scenes contain a few interacting entities, such as robot arms, objects, and a table, and an action directly affects only some of them (\cref{fig:overview}). \method encodes every frame independently with Slot Attention~\cite{locatello2020slot} from the same learned initial slots, so that each slot tracks the same entity across time. Each slot receives its own action-dependent scale and shift through FiLM~\cite{perez2018film}, letting the model learn how an action affects each entity, and a compact transformer~\cite{vaswani2017attention} models the interactions between slots. To keep long rollouts stable, we constrain encoded and predicted slots to a unit hypersphere and learn residual dynamics in this space. We train encoder, decoder, and dynamics jointly from scratch: a reconstruction loss preserves visual information, and a latent consistency loss makes the slots predictable. With only a few slots per frame, the dynamics model attends over a few dozen tokens, and planning and policy learning happen directly in slot space without decoding images. Learning the slots jointly with their dynamics while keeping them compact lets \method achieve higher PSNR than state-of-the-art visual world models~\cite{wang2026iws,daniel2026lpwm} at up to 315$\times$ their throughput.

We evaluate \method across 11 real and simulated environments and 17 tasks (\cref{fig:eval_overview}), covering long-horizon video prediction, rollout throughput, and control via reinforcement learning, planning, and behavior cloning. And we list our contributions as follows:
\begin{enumerate}[itemsep=1pt, topsep=2pt, parsep=0pt, partopsep=0pt]
\item We introduce \method, an object-centric world model that jointly learns object slots and residual dynamics on a unit hypersphere, with slot-specific action-conditioning. (\cref{sec:method})
\item Our approach produces more accurate long-horizon rollouts than prior visual world models~\cite{wang2026iws, daniel2026lpwm} on real robot data, while also achieving up to 315$\times$ higher throughput. (\cref{sec:video}, \cref{sec:speed})
\item We demonstrate that policies trained in seconds entirely inside \method beat policies trained for hours inside IWS when evaluated on real hardware, and also show that our method supports planning and behavior cloning. (\cref{sec:rl}, \cref{sec:realtime}, \cref{sec:planning}, \cref{sec:bc})
\item We extend \method to 3-D scenes, where it renders better images than a dense 3-D world model with a latent about $1000\times$ smaller. (\cref{sec:3d})
\end{enumerate}
Code and videos are available on our \href{https://slotworld.github.io/}{project page}.

%% file: figures/overview_tikz.tex
\begin{tikzpicture}[font=\small, >={Stealth[length=2.1mm]}, line width=0.7pt]
\definecolor{ink}{RGB}{45,52,64}       \definecolor{soft}{RGB}{115,123,135}
\definecolor{sA}{RGB}{230,126,34}
\definecolor{sB}{RGB}{41,128,185}
\definecolor{sC}{RGB}{142,68,173}
\definecolor{sD}{RGB}{127,140,141}
\definecolor{glass}{RGB}{214,230,245}  \definecolor{encC}{RGB}{52,101,164}  \definecolor{decC}{RGB}{56,142,60}  \definecolor{lossC}{RGB}{192,57,43}
\tikzset{
  frame/.style={inner sep=0pt, draw=white, line width=1.2pt, drop shadow={opacity=0.22, shadow xshift=0.6mm, shadow yshift=-0.6mm}},
  card/.style={inner sep=0pt, rounded corners=2pt, draw=#1, line width=1.1pt, fill=white, drop shadow={opacity=0.16, shadow xshift=0.5mm, shadow yshift=-0.5mm}},
  op/.style={rounded corners=7pt, draw=#1!70!black, fill=#1!10, text=#1!50!black, align=center, inner xsep=5pt, inner ysep=3pt, font=\small, drop shadow={opacity=0.12}},
  flow/.style={->, line width=1.0pt, ink!70},
  note/.style={font=\footnotesize, text=soft, align=center},
}

\def\sw{2.45cm}
\node[frame, opacity=0.55] (f3) at (0.55,1.42) {\includegraphics[width=\sw]{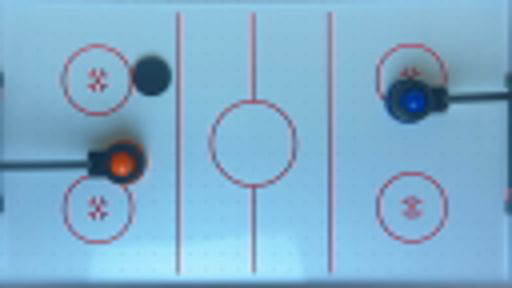}};
\node[frame, opacity=0.78] (f2) at (0.55,0.00) {\includegraphics[width=\sw]{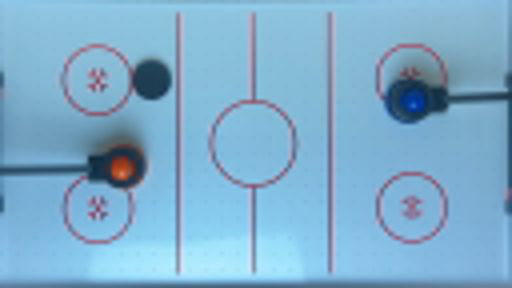}};
\node[frame] (f1) at (0.55,-1.42) {\includegraphics[width=\sw]{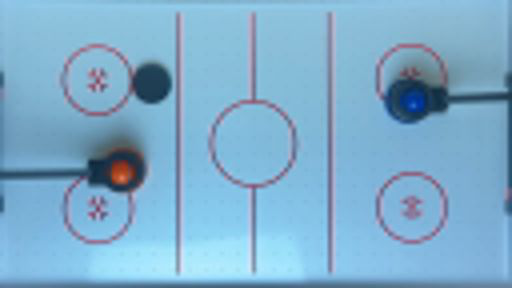}};
\foreach \n/\t in {f3/{t-2}, f2/{t-1}, f1/t} \node[font=\footnotesize, text=soft, anchor=east] at ($(\n.west)+(-0.04,0)$) {$o_{\t}$};
\draw[ink!25, line width=0.6pt] ($(f3.north east)+(0.12,0)$) -- ($(f1.south east)+(0.12,0)$);

\node[op=encC] (enc) at (3.40,0) {Encoder $\varphi$\\[-1pt]\footnotesize Slot Attention};
\draw[flow] ($(f2.east)+(0.12,0)$) -- (enc.west |- f2.east);

\def\cw{1.22cm}
\foreach \y/\c/\f/\l [count=\i] in {1.42/sA/slot_lmallet/left mallet, 0.48/sB/slot_rmallet/right mallet, -0.46/sC/slot_puck/puck, -1.40/sD/slot_table/table}{
  \node[card=\c] (c\i) at (5.50,\y) {\includegraphics[width=\cw]{figures/fig1/\f.png}};
  \draw[\c, line width=0.85pt, opacity=0.85] (enc.east) .. controls +(0.45,0) and +(-0.45,0) .. (c\i.west);
}
\node[font=\small, text=ink, anchor=south] at (5.50,1.88) {slots $S_t$};

\coordinate (O) at (9.05,0.0); \def\R{1.50}
\shade[inner color=white, outer color=glass] (O) circle (\R);
\draw[sB!22, line width=0.45pt] (O) ellipse (\R cm and 0.37cm);
\draw[sB!16, line width=0.45pt] (O) ellipse (0.54cm and \R cm);
\draw[sB!35, line width=0.6pt] (O) circle (\R);
\foreach \c/\bx/\by/\cx/\cy [count=\i] in
  {sA/-0.62/0.88/-0.14/1.05,
   sB/0.78/0.66/1.06/0.24,
   sC/0.30/-0.86/-0.22/-0.98,
   sD/-0.86/-0.18/-0.58/0.12}{
  \coordinate (p\i) at ($(O)+(\bx,\by)$); \coordinate (q\i) at ($(O)+(\cx,\cy)$);
  \draw[\c, line width=0.85pt, opacity=0.85, shorten >=2.8pt] (c\i.east) .. controls +(0.75,0) and +(-0.6,0) .. (p\i);
  \fill[\c] (p\i) circle (2.6pt);
  \draw[->, \c, line width=1.1pt, shorten <=3.1pt, shorten >=3.1pt] (p\i) to[bend left=20] (q\i);
  \draw[\c, line width=1.1pt, fill=white] (q\i) circle (2.5pt);
}
\foreach \a/\b in {1/2,2/3,3/4,4/1,1/3} \draw[ink!28, densely dotted, line width=0.55pt, shorten <=3pt, shorten >=3pt] (p\a) -- (p\b);
\node[op=sA] (act) at ($(O)+(0,2.05)$) {action $a_t$};
\foreach \c [count=\i] in {sA,sB,sC,sD}
  \draw[\c, line width=0.7pt, opacity=0.6, shorten >=3.5pt] (act.south) .. controls +(0,-0.55) and +(0,0.6) .. (p\i);
\node[note, anchor=north] at ($(O)+(0,-\R-0.06)$) {dynamics $f$\\[-1pt]on $\mathbb{S}^{D-1}$};

\foreach \c [count=\i] in {sA,sB,sC,sD}{
  \node[circle, draw=\c, line width=1.1pt, fill=white, minimum size=0.36cm, inner sep=0pt] (h\i) at (11.55,1.16-0.77*\i+0.77) {};
  \fill[\c] (h\i) circle (1.5pt);
}
\node[font=\small, text=ink, anchor=south] at ($(h1.north)+(0,0.10)$) {$\hat S_{t+1}$};
\draw[flow] ($(O)+(\R+0.08,0)$) -- ($(h2.west)!0.5!(h3.west)+(-0.3,0)$);

\node[op=decC] (dec) at (12.95,0) {Decoder $\psi$};
\foreach \i in {1,...,4} \draw[ink!45, line width=0.6pt] (h\i.east) .. controls +(0.35,0) and +(-0.3,0) .. (dec.west);
\foreach \f/\y/\t/\n in {frame_03/1.42/{t+1}/r1, frame_31/0.00/{t+30}/r2, frame_63/-1.42/{t+60}/r3}{
  \node[frame] (\n) at (15.45,\y) {\includegraphics[width=\sw]{figures/fig1/\f.png}};
  \node[font=\footnotesize, text=soft, anchor=west] at ($(\n.east)+(0.04,0)$) {$\hat o_{\t}$};}
\draw[ink!25, line width=0.6pt] ($(r1.north west)+(-0.12,0)$) -- ($(r3.south west)+(-0.12,0)$);
\draw[flow] (dec.east) -- ($(dec.east -| r2.west)+(-0.12,0)$);
\node[note, anchor=south] at ($(r1.north)+(0,0.04)$) {rendered for viewing};

\def\ly{2.68}\def\lg{0.09}
\def\yf{2.13}\def\ys{2.23}\def\yp{1.88}
\draw[<->, densely dashed, lossC, line width=0.8pt, rounded corners=7pt]
  (0.55,\yf+\lg) -- (0.55,\ly) -- node[above=1.5pt, font=\footnotesize, text=lossC] {$\mathcal{L}_\text{rec}$: $\psi(S_t)$ reconstructs $o_t$} (5.22,\ly) -- (5.22,\ys+\lg);
\draw[<->, densely dashed, lossC, line width=0.8pt, rounded corners=7pt]
  (5.78,\ys+\lg) -- (5.78,\ly) -- node[above=1.5pt, font=\footnotesize, text=lossC] {$\mathcal{L}_\text{cons}$: predicted slots match $\varphi(o_{t+1})$} (11.55,\ly) -- (11.55,\yp+\lg);
\coordinate (entry) at ($(O)+(-130:\R)$);
\draw[->, line width=0.9pt, sA!80!black] ($(h4.south)+(0,-0.05)$) -- ++(0,-1.0) coordinate (lb)
  -- node[below, font=\footnotesize, text=sA!70!black] {rollout: feed $\hat S_{t+1}$ back as the newest slots and repeat} (lb -| entry)
  -- ($(entry)+(0,-0.04)$);
\pgfresetboundingbox
\path[use as bounding box] (-1.15,-2.80) rectangle (17.30,3.12);
\end{tikzpicture}

%% file: sec/2_related.tex
\section{Related work}
\label{sec:related}

\paragraph{Object-centric learning and dynamics.}
Early object-centric models learn to decompose a scene into latent entities via reconstruction~\cite{burgess2019monet,greff2019iodine}. Slot Attention~\cite{locatello2020slot} groups image features through competing slots, while SAVi~\cite{kipf2022savi,elsayed2022savipp} propagates slots across video frames. Subsequent work scales object discovery to real data through stronger decoders, pretrained features, and temporal objectives~\cite{singh2022steve,seitzer2023dinosaur,zadaianchuk2023videosaur,aydemir2023solv,wu2023slotdiffusion}. Dynamics over entities are learned contrastively in C-SWM~\cite{kipf2020cswm} and generatively in G-SWM~\cite{lin2020gswm}, while SlotFormer~\cite{wu2023slotformer} and OCVP~\cite{villar2023ocvp} learn Transformer dynamics over slots from frozen encoders, and SlotSSMs~\cite{jiang2024slotssms} give each slot its own state-space model. FOCUS~\cite{ferraro2025focus} and SOLD~\cite{mosbach2025sold} use object-centric world models for reinforcement learning (RL), while Yoon~\etal~\cite{yoon2023investigation} study pretrained object-centric representations for control. Building on DLP and DDLP~\cite{daniel2022dlp,daniel2024ddlp}, LPWM~\cite{daniel2026lpwm} jointly learns latent particle representations and stochastic action-conditioned dynamics as a variational autoencoder. However, LPWM is designed for goal-conditioned imitation learning rather than RL. \method combines joint representation learning with deterministic residual dynamics over object slots on a unit hypersphere and slot-specific FiLM conditioning, enabling efficient policy training in imagination.

\paragraph{World models for control.}
World models predict the effects of actions for planning~\cite{hafner2019planet,schrittwieser2020muzero,hansen2022tdmpc,hansen2024tdmpc2} and policy learning from imagined experience~\cite{ha2018worldmodels,janner2019mbpo,kaiser2020simple,hafner2020dreamer,hafner2025training,micheli2023iris,alonso2024diamond}. Early video prediction models predict pixels directly~\cite{finn2016unsupervised,denton2018svg}, while recent generative models simulate increasingly complex interactions~\cite{yang2024unisim,bruce2024genie,nvidia2025cosmos,wang2026iws}. IWS~\cite{wang2026iws} and Dreamer~4~\cite{hafner2025training} learn dynamics on frozen autoencoder representations, DINO-WM~\cite{zhou2024dinowm} plans on frozen DINOv2~\cite{oquab2024dinov2} features, and V-JEPA~2~\cite{assran2025vjepa2} learns dynamics on top of a frozen video encoder. These methods do not adapt representations to the dynamics objective, and predicting dense visual features at every step greatly limits throughput. In contrast, PLDM~\cite{sobal2025pldm} and LeWM~\cite{maes2026lewm} jointly learn representation and dynamics using a joint-embedding prediction objective without reconstruction, but neither has been shown to support policy learning in imagination. \method also learns its representation end to end, but uses reconstruction to avoid collapse and supports both real-time planning and policy learning in seconds.

\paragraph{Representations for control.}
Robot policies often use frozen visual representations pretrained on generic images~\cite{oquab2024dinov2,fan2025webssl} or egocentric video~\cite{nair2022r3m,majumdar2023vc1}. DynaMo~\cite{cui2024dynamo} instead pretrains on in-domain video using a dynamics objective. Many self-predictive methods stop gradients through target representations, often computed by a moving-average encoder, to avoid collapse~\cite{grill2020byol,schwarzer2021spr,assran2023ijepa}. We backpropagate the consistency loss through both prediction and target, using reconstruction to prevent collapse.

%% file: sec/3_method.tex
\section{Method}
\label{sec:method}

We propose \textbf{\method}, an object-centric world model for accurate long-horizon prediction and high-throughput RL. Our model represents each frame by a compact set of object slots on a unit hypersphere and models residual dynamics via slot-specific action conditioning. We train encoder, decoder, and dynamics model jointly, while planning and policy learning are carried out directly in slot space. An overview of \method is shown in \cref{fig:overview}.

\subsection{Problem definition and notation}
\label{sec:method_problem}

Given the current camera image and a sequence of robot actions, we want to predict the images that follow. Formally, the input is a sequence of RGB frames $(o_t)_{t=1}^{T}$, $o_t \in \R^{3\times H_o\times W_o}$, together with actions $(a_t)_{t=1}^{T}$, $a_t \in \R^{A}$, where $a_t$ drives the transition from $o_t$ to $o_{t+1}$. \method consists of three functions. The \emph{encoder} $\varphi$ maps a frame to $N$ slots on the unit hypersphere, the \emph{decoder} $\psi$ maps a set of slots back to a frame, and the \emph{dynamics} $f$ maps the last $H$ slot sets and actions to the next slot set:
\begin{gather}
  S_t = \varphi(o_t), \qquad \hat{o}_t = \psi(S_t), \label{eq:perception} \\
  \hat{S}_{t+1} = f\big(S_{t-H+1:t},\, a_{t-H+1:t}\big), \label{eq:dynamics}
\end{gather}
where $S_t = (s_t^1,\dots,s_t^N)$ and each slot $s_t^n$ lies on the unit hypersphere $\Sph^{D-1} = \{x \in \R^D : \norm{x}_2 = 1\}$, with $D$ the slot dimension. Prediction happens entirely in the slot space. A rollout feeds each predicted slot set back to $f$, and $\psi$ is only used when we want images. All three are learned jointly from video and actions, without object labels.

\subsection{Object-centric encoding}
\label{sec:method_perception}

Our encoder decomposes each frame into a few entities, allowing the dynamics model to track each entity over time and to apply actions selectively. To make slots comparable across time steps, we use Slot Attention with a shared slot initialization, and constrain all slots to a unit hypersphere to prevent their scale from drifting during long rollouts.

\paragraph{Frame encoder.}
A convolutional network maps $o_t$ to a grid of features, and a learned 2D position embedding is added to them. A per-location MLP projects each feature to a token, giving $M$ tokens $X_t \in \R^{M\times d}$.

\paragraph{Slot Attention.}
We group tokens into $N$ slots using Slot Attention~\cite{locatello2020slot}. Starting from initial slots $Z^{(0)} \in \R^{N\times D}$, each iteration lets slots compete for tokens via multi-head attention with a softmax over slots, aggregates the tokens assigned to each slot, and updates the slot with a GRU~\cite{cho2014gru}; a residual MLP is applied after the final iteration.

Unlike SAVi~\cite{kipf2022savi}, which initializes the slots of frame $t$ from those of frame $t-1$, we encode each frame independently from the same $N$ learned vectors $Z^{(0)}$. As a result, the $n$-th slot tends to bind to the same entity across frames, yielding a consistent slot order without recurrence, and encoding errors do not propagate from one frame to the next.

\paragraph{Slots on the unit hypersphere.}
The output $Z_t = (z_t^1,\dots,z_t^N)$ of Slot Attention is projected onto the unit hypersphere $s_t^n = z_t^n / \norm{z_t^n}_2$.

We apply the same projection to the inputs and outputs of the dynamics model (\cref{sec:method_dynamics}), such that encoded and predicted slots share the same space~\cite{wang2020hypersphere,loshchilov2025ngpt}. Without this constraint, the norm of predicted slots may drift over a long rollout to values not encountered during training. On the hypersphere, the squared distance between two slots reduces to $2 - 2\cos(\cdot,\cdot)$, so the consistency loss in \cref{sec:method_training} depends only on slot directions. We compare against learned normalization layers in \cref{sec:ablations}.

\paragraph{Slot decoder.}
We adopt a spatial-broadcast decoder~\cite{watters2019sbd} $\psi$. Each slot is broadcast onto a coarse grid with a learned 2D position embedding, and a shared CNN upsamples it to an RGB image $\hat{o}^n$ and an alpha logit map $\alpha^n$. The output frame is obtained by blending the slot images with masks normalized across slots via a softmax,
\vspace{-0.1in}
\begin{equation}
  \psi(S) = \sum_{n=1}^{N} m^n \odot \hat{o}^n, \qquad m^n = \frac{\exp \alpha^n}{\sum_{k=1}^{N} \exp \alpha^k},
  \label{eq:decoder}
  \vspace{-0.05in}
\end{equation}
where $m^n$ marks the image region explained by slot $n$.

\subsection{Action-conditioned slot dynamics}
\label{sec:method_dynamics}

Actions typically affect only a subset of entities directly (\eg, a robot arm), which may in turn influence others through contact (\eg, the arm pushing the T). We capture the former with per-slot action conditioning and the latter with attention between slots.

Our dynamics model $f$ is a Transformer~\cite{vaswani2017attention} operating on the $H\times N$ slots of the history window, each linearly projected to the model width and summed with a learned time-step embedding. Notably, we do not use slot-index embeddings, such that slots are distinguished only by their content and the action conditioning described below.

\paragraph{Slot-routed FiLM.}
To allow actions to affect entities differently, we condition each slot on the action separately via FiLM~\cite{perez2018film}. Specifically, an MLP $g$ embeds the action and a linear map $W$ predicts a scale and shift for each of the $N$ slots, which modulate the corresponding slot tokens:
\vspace{-0.1in}
\begin{gather}
  \big(\gamma_t^n, \beta_t^n\big)_{n=1}^{N} = W g(a_t), \nonumber \\
  x_t^n \leftarrow \big(1 + \gamma_t^n\big) \odot x_t^n + \beta_t^n ,
  \label{eq:film}
\end{gather}
where $x_t^n$ denotes the token of slot $n$ at time $t$. Since slot order is consistent across frames, $W$ can learn which slots are affected by an action and to what extent. We compare against a shared FiLM in \cref{sec:ablations}.

\paragraph{Residual prediction on the sphere.}
Pre-norm Transformer layers process the modulated tokens with a block-causal mask: each token attends to all slots of its own and earlier time steps. The output tokens of the last time step are projected back to the slot dimension as updates $\delta_t^n$. These updates are added to the current slots and projected back onto the hypersphere:
\begin{equation}
  \hat{s}_{t+1}^n = \frac{s_t^n + \delta_t^n}{\norm{s_t^n + \delta_t^n}_2}.
  \label{eq:residual}
\end{equation}
This residual formulation allows static entities to be modeled with a zero update, while the projection keeps predictions on the hypersphere, so they can be fed back as inputs.

\begin{figure*}[t]
  \centering
  \resizebox{\linewidth}{!}{\input{figures/eval_overview_tikz}}%
  \vspace{-0.3in}
  \caption{\textbf{Evaluation overview.} Long-horizon video prediction on four real bimanual tasks and a real air hockey table (\cref{sec:video}); RL in imagination and real-time planning on the same table, shown in the browser where a person plays the policy trained inside \method (\cref{sec:rl,sec:realtime}); goal-conditioned planning on PushT, Cube, and Reacher, and on Granular with replanning (\cref{sec:planning}); behavior cloning with frozen slots on PushT, BlockPush, and two-cube stacking (\cref{sec:bc}); and 3D world modeling from RGB-D cameras on Cloth, T-Pushing, Assembly, and Box packing (\cref{sec:3d}).}
  \label{fig:eval_overview}
  \vspace{-0.1in}
\end{figure*}
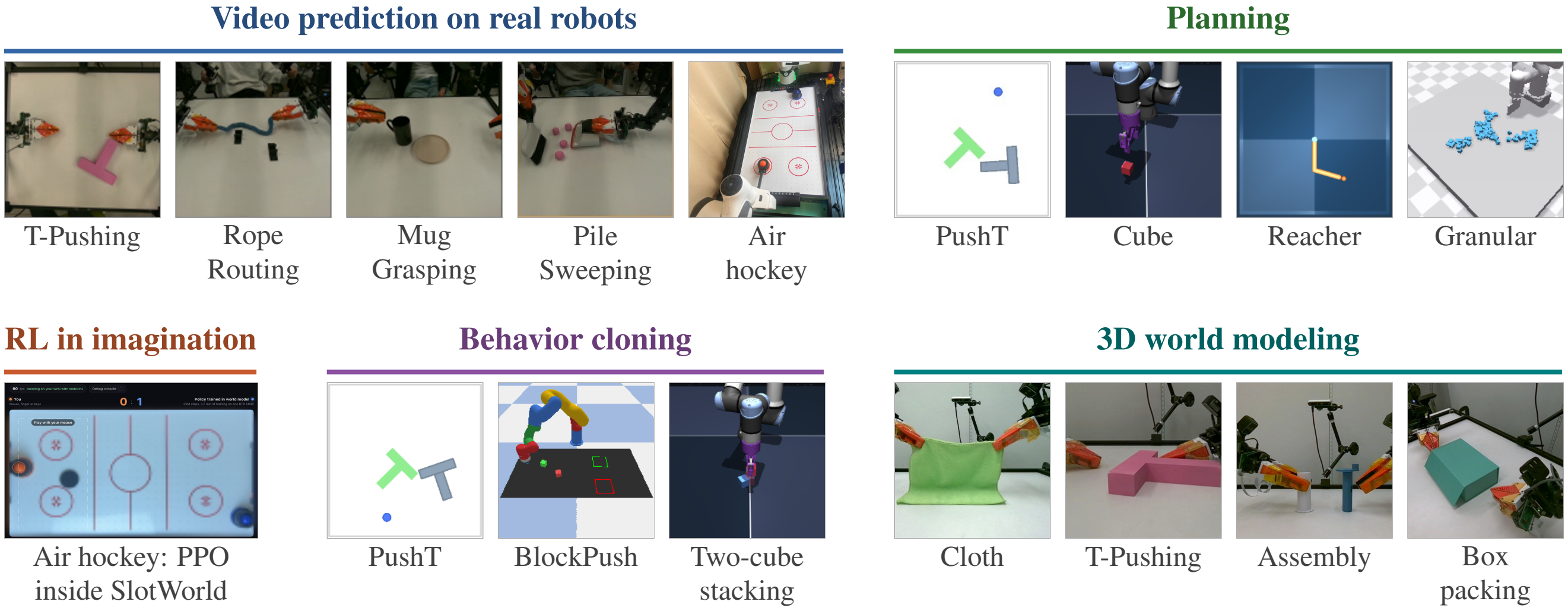

\subsection{Training}
\label{sec:method_training}

We train encoder, decoder, and dynamics model jointly from scratch, using a reconstruction loss to ground slots in the image, a consistency loss to make them predictable, and noise on the slot history for robust rollouts.

\paragraph{Training losses.}
The model is trained on clips of $T$ frames with the loss
\begin{equation}
  \mathcal{L} = \mathcal{L}_\text{rec} + \lambda\, \mathcal{L}_\text{cons}.
  \label{eq:loss}
\end{equation}
Here, the loss $\mathcal{L}_\text{rec} = \frac{1}{T}\sum_{t} \big[\tfrac{1}{3 H_o W_o}\norm{\psi(\varphi(o_t)) - o_t}_2^2 + \mu\, \mathrm{LPIPS}\big(\psi(\varphi(o_t)), o_t\big)\big]$, a mean squared pixel error plus an optional perceptual term~\cite{zhang2018lpips} ($\mu=0$ unless stated otherwise), ensures that slots carry visual information via reconstruction. The consistency loss trains $f$ to predict the encoded slots of the next frame,
\begin{equation}
  \mathcal{L}_\text{cons} = \frac{1}{(T-1)ND} \sum_{t=1}^{T-1} \sum_{n=1}^{N} \norm{\hat{s}_{t+1}^n - s_{t+1}^n}_2^2 ,
  \label{eq:cons}
\end{equation}
where $\hat{S}_{t+1}$ is predicted in one step from the encoded slots $S_{\tau:t}$, $\tau = \max(1, t-H+1)$, and actions $a_{\tau:t}$. Every frame after the first is a target, and the $T-1$ predictions of a clip are computed in parallel. On air hockey, the loss also covers a second step, predicted from the first prediction. We do not stop gradients on either side of \cref{eq:cons}. The loss therefore trains the encoder as well, toward slots that are easy to predict from the past, and $\mathcal{L}_\text{rec}$ keeps them consistent with the image.

\paragraph{Noisy history.}
At test time, $f$ receives its own predictions, which contain small errors that encoded slots do not have. To train $f$ on such inputs, we perturb the history slots and project them back onto the sphere, $\tilde{s}_t^n = (s_t^n + \epsilon)/\norm{s_t^n + \epsilon}_2$ with $\epsilon \sim \mathcal{N}(0, \sigma^2 I)$, and keep the targets in \cref{eq:cons} unperturbed.

\paragraph{Rollout.}
At test time, \method encodes the conditioning frames with $\varphi$ and rolls out autoregressively. Each predicted slot set is appended to the window of the last $H$ slot sets, together with the next action, and fed back into $f$. For goal-conditioned planning, we search for an action sequence whose predicted final slots match the slots of a goal image (\cref{sec:planning}).

\paragraph{Efficiency.}
\label{sec:method_speed}
\method achieves high throughput for three reasons. First, its state is compact: with $N=4$ slots and a history of $H=4$ steps, the 17.5M-parameter model attends over only 16 tokens (40 on air hockey, where $H=10$), whereas models built on pretrained features use hundreds of patch tokens per frame. Second, rollouts never leave slot space, as planning compares predicted and goal slots directly and small probes recover the object positions needed for RL rewards. Third, fixed tensor shapes allow us to capture a rollout step as a CUDA graph, run it in half precision, and step thousands of environments at once (\cref{sec:speed}).

%% file: figures/eval_overview_tikz.tex
\begin{tikzpicture}[font=\small, line width=0.6pt]
\definecolor{grpA}{RGB}{52,101,164} \definecolor{grpC}{RGB}{56,142,60} \definecolor{grpD}{RGB}{140,80,160} \definecolor{grpB}{RGB}{200,90,46}
\definecolor{grpE}{RGB}{0,128,128}
\def\ts{1.52}
\def\gp{0.16}
\def\gg{0.50}
\def\ry{-3.15}
\tikzset{tl/.style={inner sep=0pt, anchor=north west, draw=black!35, line width=0.5pt}}
\newcommand{\widetile}[5]{\node[tl] (t) at ({#1},{#2}) {\includegraphics[width=#3 cm, height=\ts cm]{figures/fig2/#4}};
  \node[font=\footnotesize, anchor=north, text=black!75, align=center, inner sep=1pt] at ($(t.south)+(0,-0.03)$) {#5};}
\newcommand{\tile}[4]{\node[tl] (t) at ({#1},{#2}) {\includegraphics[width=\ts cm, height=\ts cm]{figures/fig2/#3}};
  \node[font=\footnotesize, anchor=north, text=black!75, align=center, inner sep=1pt] at ($(t.south)+(0,-0.03)$) {#4};}
\newcommand{\group}[5]{\draw[#4, line width=1.3pt] (#1,{#3+0.10}) -- (#2,{#3+0.10});
  \node[font=\small\bfseries, text=#4!75!black, anchor=south, inner xsep=0pt] at ({(#1+#2)/2},{#3+0.13}) {#5};}

\foreach \f/\l [count=\i from 0] in {tpushing_sq/T-Pushing, rope_sq/Rope\\Routing, mug_sq/Mug\\Grasping, sweep_sq/Pile\\Sweeping, table_photo_sq/Air\\hockey}
  {\tile{\i*(\ts+\gp)}{0}{\f}{\l}}
\pgfmathsetmacro{\aend}{5*\ts+4*\gp}
\group{0}{\aend}{0}{grpA}{Video prediction on real robots}

\pgfmathsetmacro{\bstart}{\aend+\gg}
\foreach \f/\l [count=\i from 0] in {data_plan_pusht/PushT, data_plan_cube/Cube, data_plan_reacher/Reacher, data_plan_granular/Granular}
  {\tile{\bstart+\i*(\ts+\gp)}{0}{\f}{\l}}
\pgfmathsetmacro{\bend}{\bstart+4*\ts+3*\gp}
\group{\bstart}{\bend}{0}{grpC}{Planning}

\pgfmathsetmacro{\rw}{\ts*1.63}
\pgfmathsetmacro{\gtwo}{(\bend-\rw-(3*\ts+2*\gp)-(4*\ts+3*\gp))/2}
\widetile{0}{\ry}{\rw}{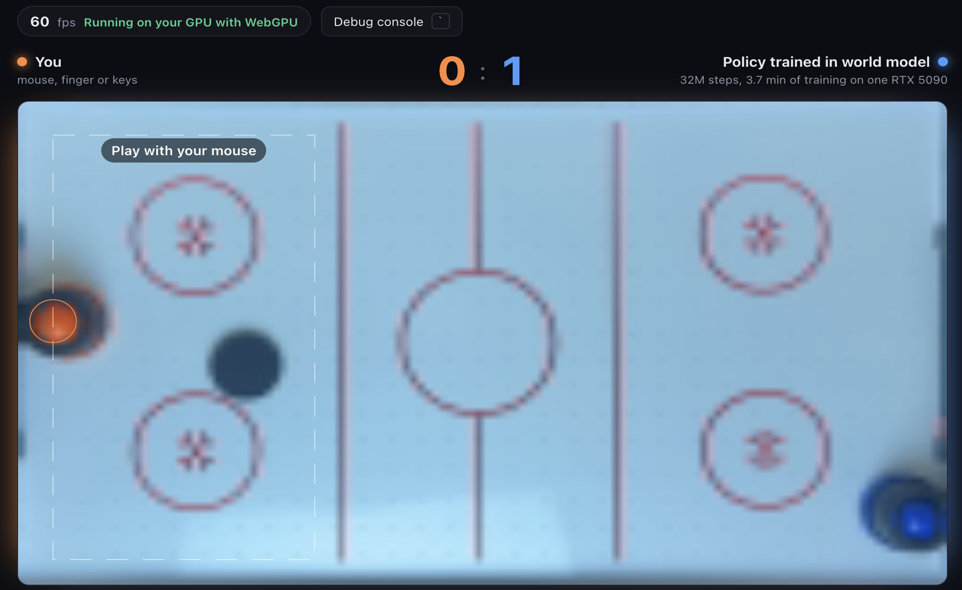}{Air hockey: PPO\\inside \method}
\group{0}{\rw}{\ry}{grpB}{RL in imagination}

\pgfmathsetmacro{\cstart}{\rw+\gtwo}
\foreach \f/\l [count=\i from 0] in {data_bc_pusht/PushT, data_bc_blockpush/BlockPush, data_bc_twocube/Two-cube\\stacking}
  {\tile{\cstart+\i*(\ts+\gp)}{\ry}{\f}{\l}}
\pgfmathsetmacro{\cend}{\cstart+3*\ts+2*\gp}
\group{\cstart}{\cend}{\ry}{grpD}{Behavior cloning}

\pgfmathsetmacro{\dstart}{\cend+\gtwo}
\foreach \f/\l [count=\i from 0] in {data_3d_cloth.jpg/Cloth, data_3d_tpushing.jpg/T-Pushing, data_3d_assembly.jpg/Assembly, data_3d_box.jpg/Box\\packing}
  {\tile{\dstart+\i*(\ts+\gp)}{\ry}{\f}{\l}}
\pgfmathsetmacro{\dend}{\dstart+4*\ts+3*\gp}
\group{\dstart}{\dend}{\ry}{grpE}{3D world modeling}

\pgfresetboundingbox
\path[use as bounding box] (0,{\ry-2.85}) rectangle (\bend,0.66);
\end{tikzpicture}

%% file: sec/4_experiments.tex
\section{Experiments}
\label{sec:experiments}

We evaluate \method on long-horizon video prediction, rollout throughput, policy learning in imagination, planning, and behavior cloning (\cref{fig:eval_overview}). Across 11 environments and 17 tasks, we address the following questions:
\begin{enumerate}[itemsep=1pt, topsep=2pt, parsep=0pt, partopsep=0pt]
    \item How does \method compare with prior world models in the accuracy (\cref{sec:video}) and speed (\cref{sec:speed}) of long rollouts of real robot interaction?
    \item Can \method be used for control? Specifically, can a policy trained entirely inside \method with reinforcement learning transfer to real hardware (\cref{sec:rl}), is \method fast enough for real-time planning (\cref{sec:realtime}), and are its slots useful for goal-conditioned planning (\cref{sec:planning}) and behavior cloning (\cref{sec:bc})?
    \item Does \method extend to 3D scenes (\cref{sec:3d})?
    \item Which design choices matter (\cref{sec:ablations})?
\end{enumerate}
Implementation details, planner settings, and all measurements are in \appref{app:implementation}.

\begin{table*}[t]
  \centering
  \caption{\textbf{Long-horizon open-loop prediction} on real robot data. Metrics are averaged over all predicted frames of 10 validation episodes per task: 200 frames per bimanual episode and 1,190 (20\,s) on air hockey.}
  \label{tab:iws}
  \vspace{-0.1in}
  \small
  \setlength{\tabcolsep}{5pt}
  \resizebox{\linewidth}{!}{\begin{tabular}{@{}lccccccccccccccc@{}}
    \toprule
    & \multicolumn{3}{c}{Air Hockey} & \multicolumn{3}{c}{T-Pushing} & \multicolumn{3}{c}{Rope Routing} & \multicolumn{3}{c}{Mug Grasping} & \multicolumn{3}{c}{Pile Sweeping} \\
    \cmidrule(lr){2-4}\cmidrule(lr){5-7}\cmidrule(lr){8-10}\cmidrule(lr){11-13}\cmidrule(lr){14-16}
    Method & PSNR$\uparrow$ & SSIM$\uparrow$ & LPIPS$\downarrow$ & PSNR$\uparrow$ & SSIM$\uparrow$ & LPIPS$\downarrow$ & PSNR$\uparrow$ & SSIM$\uparrow$ & LPIPS$\downarrow$ & PSNR$\uparrow$ & SSIM$\uparrow$ & LPIPS$\downarrow$ & PSNR$\uparrow$ & SSIM$\uparrow$ & LPIPS$\downarrow$ \\
    \midrule
    LPWM~\cite{daniel2026lpwm} & 18.69 & 0.806 & 0.172 & 26.29 & 0.884 & 0.134 & 23.17 & 0.804 & 0.150 & 23.84 & 0.785 & 0.138 & 27.30 & 0.842 & 0.107 \\
    IWS~\cite{wang2026iws}     & 24.95 & 0.882 & 0.126 & 26.29 & 0.869 & 0.115 & 25.17 & 0.842 & 0.129 & 24.13 & 0.811 & 0.117 & 28.31 & 0.852 & 0.128 \\
    \midrule
    \method (ours)             & \textbf{26.03} & \textbf{0.956} & \textbf{0.043} & \textbf{29.71} & \textbf{0.931} & \textbf{0.098} & \textbf{27.51} & \textbf{0.893} & \textbf{0.116} & \textbf{25.85} & \textbf{0.841} & \textbf{0.097} & \textbf{30.20} & \textbf{0.902} & \textbf{0.105} \\
    \bottomrule
  \end{tabular}}
\end{table*}

\begin{figure*}[t]
  \centering
  \includegraphics[width=\linewidth]{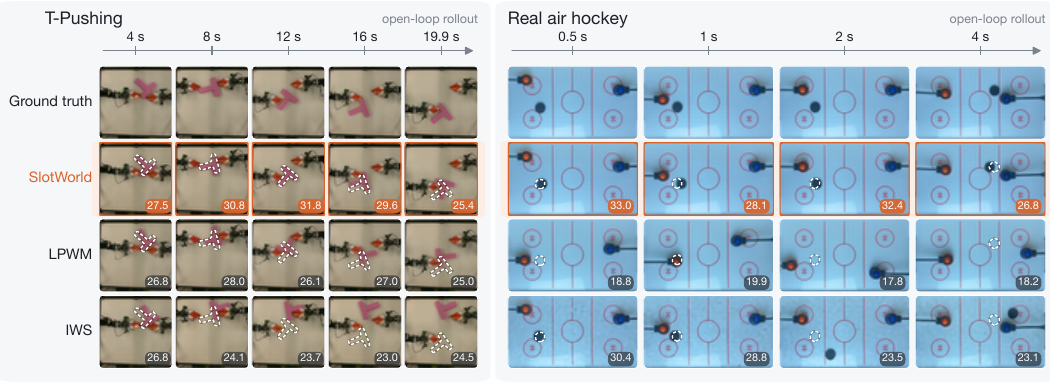}
  \vspace{-0.25in}
  \caption{\textbf{Open-loop predictions on T-Pushing and air hockey} (one validation episode each). Columns are seconds into the rollout. The dashed outline marks the true T or puck, and each frame shows its PSNR (higher is better). Conditioning as in \cref{tab:iws}.}
  \label{fig:qualitative}
  \vspace{-0.1in}
\end{figure*}

\subsection{Long-horizon video prediction}
\label{sec:video}

\paragraph{Datasets.}
We use real air hockey and the four real-world bimanual manipulation tasks released with IWS~\cite{wang2026iws}: T-Pushing, Rope Routing, Mug Grasping, and Pile Sweeping. Our air hockey dataset consists of 500 training and 10 validation rallies of 1,200 frames each (20\,s at 60\,Hz), recorded on a real table with two robot-controlled mallets. This is our most challenging prediction task, as the scene evolves at 60\,Hz and small errors in predicted contacts with walls or mallets alter the puck's trajectory for the remainder of a rally. Frames are $128\times128$, metrics are computed on the $72\times128$ table region, and the 4-D action is the planar target of both mallets. \method uses $N=4$ slots on this data. Each bimanual task has about 600 training and 10 validation episodes at $128\times128$, and the action is the next end-effector target of the arms. \method uses four to six slots per task.

\paragraph{Baselines.}
We compare with two models that differ from \method in complementary ways. IWS~\cite{wang2026iws} is the strongest published model on these tasks. It is built in two stages: it first trains an autoencoder, freezes it, and then learns action-conditioned dynamics on a grid of latent features. Its latent is not object-centric. LPWM~\cite{daniel2026lpwm} is object-centric, like \method. It represents a frame by many latent particles and learns stochastic dynamics as a variational autoencoder. Its particles have no fixed order across frames, and all particles receive the same action.

\paragraph{Protocol.}
We evaluate open loop. The model sees one ground-truth frame and is rolled out with the recorded actions to the end of the episode, using its own predictions as history. For air hockey, our method and IWS both use 10 conditioning frames such that puck velocity can be inferred. \method uses a history of up to 4 frames on the bimanual tasks whereas IWS uses 10. LPWM sees 4 frames and thus has an advantage; its full-frame air hockey predictions are cropped to the table region. IWS is evaluated from the authors' checkpoints (on air hockey: trained by us with the official code), and LPWM is trained on the same data with its official code until convergence (150 epochs). We report PSNR, SSIM~\cite{wang2004ssim}, and LPIPS~\cite{zhang2018lpips} (VGG), averaged over all predicted frames of the 10 validation episodes.

\paragraph{Results.}
As shown in \cref{tab:iws}, \method has the highest PSNR and SSIM and the lowest LPIPS on all five tasks, although it sees a single frame on the bimanual tasks. The gap in SSIM and LPIPS is largest on air hockey, which has the longest horizon. Over a 20\,s rally, the LPIPS of \method is a third of that of IWS. We attribute this to training the slots together with the dynamics. IWS freezes its latent before it learns the dynamics, and nothing pushes that latent to be predictable. The slots of \method, in contrast, are shaped by the prediction loss. \Cref{fig:qualitative} shows example rollouts. \method keeps the T at its true position for the first 12\,s and tracks the puck for the first 2\,s. In the same episodes, IWS loses the T after a few seconds and its puck drifts away, and LPWM places the puck and mallets wrongly from the start. Per-step errors are in \appref{app:horizon}.

\subsection{Throughput}
\label{sec:speed}

\paragraph{Setup.}
We measure environment steps per second on one RTX 5090 as the number of parallel environments grows, for the air hockey models of \cref{sec:rl}. A step predicts the next state of every environment from its history and actions, either in latent space, as in RL and planning, or decoded to an image as well. Each model runs in its fastest measured setting.

\paragraph{Results.}
As shown in \cref{fig:throughput}, \method steps its dynamics 19$\times$ faster than IWS with one environment and 315$\times$ faster with many, and is still 109$\times$ faster when every frame is decoded\ (\cref{tab:throughput}). LPWM, run as released, is slower than IWS. This speedup is largely due to the compact state of \method, which attends over only a few dozen slot tokens per step, whereas IWS applies a video U-Net to a ten-frame clip of latent feature maps, requiring over 60$\times$ more floating-point operations. \method is also fast enough for interactive use, with a WebGPU implementation simulating the table at 60 frames per second in the browser of an iPhone~15. This makes RL in imagination practical (\cref{sec:rl}).

\subsection{Reinforcement learning in imagination}
\label{sec:rl}

\begin{figure}[t]
  \centering
  \includegraphics[width=0.492\linewidth]{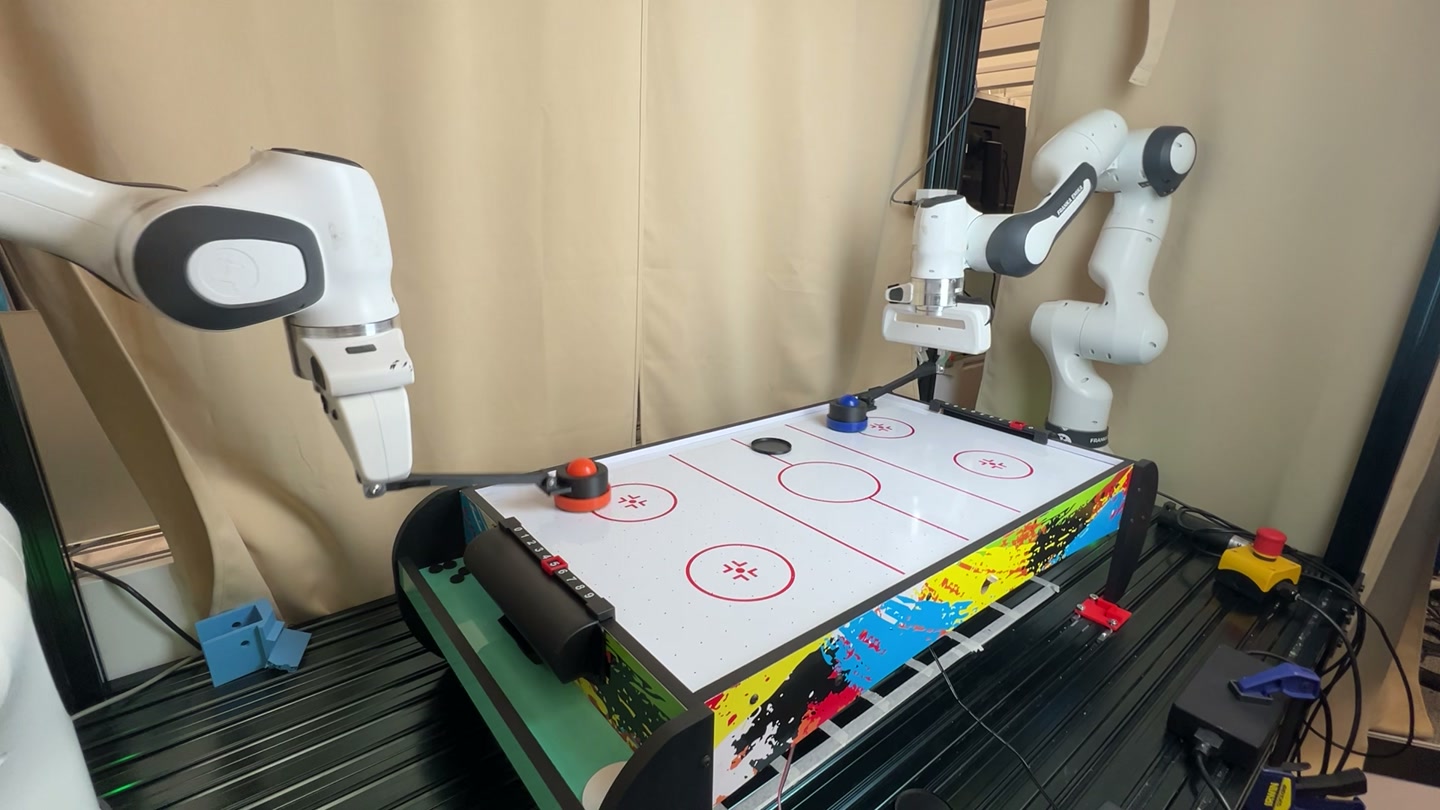}\hfill
  \includegraphics[width=0.492\linewidth]{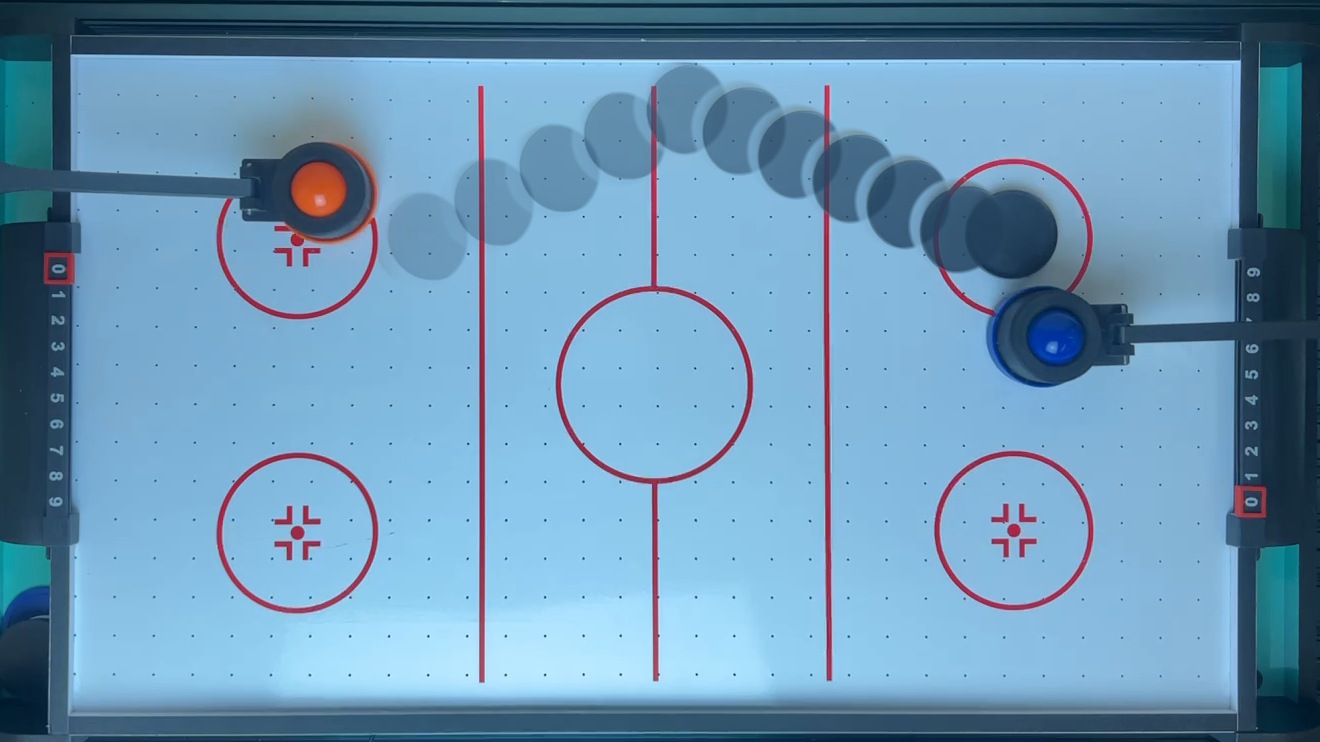}
  \vspace{-0.05in}
  \caption{\textbf{The real air hockey table.} Two robot arms hold the mallets (left). A multiple exposure from the overhead camera shows one second of play (right): the orange robot's shot bounces off the wall and reaches the blue mallet. The world model sees the table region of this view and is trained on recorded rallies.}
  \label{fig:table}
  \vspace{-0.1in}
\end{figure}

We next ask whether a policy trained entirely in imagination can transfer to real hardware. To this end, we consider a real air hockey table (\cref{fig:table}), where the policy must react quickly to a puck whose trajectory changes at every bounce. We train \method and IWS on the same recorded rallies, train a policy inside each model, and evaluate the two policies head-to-head on the real table.

\paragraph{Setup.}
Policies control their mallet by commanding a target position at 15\,Hz (one action per four model frames), and observe only the latents of recent frames produced by the world model, without access to privileged state. Rewards are computed by a referee from puck and mallet positions, which are estimated by frozen probes on the latents trained using detector labels and mallet telemetry. Specifically, a goal yields $\pm1$, stalling incurs a penalty, and a puck that vanishes costs a full goal to the player on whose half it disappears, preventing policies from exploiting prediction artifacts (\appref{app:rl_h2h}). We train all policies with PPO~\cite{schulman2017ppo} self-play on 4,096 parallel rallies (60\% against the current policy and 40\% against earlier snapshots), using the same recipe, seeds, schedule, and save points for both world models.

\paragraph{Baselines and evaluation.}
Our IWS baseline policy is trained identically on IWS latents, with IWS itself trained on the same recordings. We compare policies at matched numbers of environment steps, both in imagination and on the real table, and additionally evaluate earlier \method checkpoints against the IWS policy trained for the full 32M steps. We begin at 4M steps, since earlier checkpoints have primarily learned to defend rather than attack and most of their games end without a goal. As neither world model is a neutral judge in imagination, policies play inside both models, each encoding the judge's frames with its own world model. We report the margin, the first policy's reward minus the second's per game, over 200 games in \method and 50 in IWS. On the real table, each policy encodes the camera frames with its own world model and controls one arm. We thus compare two complete systems, each consisting of a world model and the latents it provides to the policy. Every matchup plays 20 games, each decided by the first goal: 10 with each policy on each side of the table. Training times are GPU time on RTX~5090s.

\paragraph{Results.}
On the real table, the policy trained in \method wins 19 of 20 games against the policy trained in IWS after 32M steps, and at least 15 of 20 at every matched save (\cref{tab:rl_real}). Every one of these results is significant at the 5\% level (two-sided binomial test), and 18 of 20 has $p<0.001$. It also needs far less training. After only 4M steps, which take 29\,s, it wins 18 of 20 games against the IWS policy trained for 32M steps in 15.6 GPU hours, $1{,}900\times$ longer. At matched steps, training in \method costs over $250\times$ less GPU time. A physics simulator of the table gives a judge that belongs to neither world model: there the \method policy also beats the IWS policy at 32M steps, by $+0.52\pm0.16$ per game and in 82.5\% of the decided games. The IWS policy does improve with training. Against a policy trained on the true state in this simulator, and evaluated there, it is behind by 1.41 per game at 4M steps and by 0.77 at 32M, while the \method policy is behind by only 0.38 at 4M (\appref{app:rl_h2h}). On the real table, our policy draws 10--10 with this simulator-trained policy. The \method and IWS policies share one recipe, so their gap is consistent with a difference in the physics of the two world models. In the second second of a rollout, \method predicts the puck within 8\,px of its true position in 49\% of frames, compared to 11\% for IWS. After 5\,s, a puck remains in 86\% of \method's frames and 41\% of IWS's. A policy trained in IWS sees a puck that drifts or vanishes.

\begin{table}[t]
  \centering
  \caption{\textbf{The policy trained in \method against the policy trained in IWS.} Each real matchup is 20 games, so 10 is even. Margins are \method's reward minus IWS's (a goal is $\pm1$); only those played in \method are significant at 95\% (\appref{app:rl_h2h}). At 32M steps, 87.5\% and 82.0\% of the imagined games end undecided, and \method wins 92.0\% and 66.7\% of the others.}
  \label{tab:rl_real}
  \vspace{-0.075in}
  \small
  \setlength{\tabcolsep}{0pt}
  \begin{tabular*}{\linewidth}{@{\extracolsep{\fill}}l*{4}{w{c}{1.22cm}}@{}}
    \toprule
    & \multicolumn{4}{c}{Steps of the \method policy} \\
    \cmidrule{2-5}
    & 4M & 8M & 16M & 32M \\
    \midrule
    \multicolumn{5}{@{}l}{\textbf{Training time}} \\
    \quad \method                & 29\,s & 56\,s & 1.9\,min & 3.7\,min \\
    \quad IWS, same steps        & 2.1\,h & 4.2\,h & 8.4\,h & 15.6\,h \\
    \addlinespace[4pt]
    \multicolumn{5}{@{}l}{\textbf{Games won on the real robots}, out of 20} \\
    \quad vs.\ IWS, same steps   & 16 & 15 & 15 & 19 \\
    \quad vs.\ IWS, 32M steps    & 18 & 17 & 18 & 19 \\
    \addlinespace[4pt]
    \multicolumn{5}{@{}l}{\textbf{Margin per game in imagination}, same steps} \\
    \quad played in \method      & $+0.36$ & $+0.57$ & $+0.47$ & $+0.21$ \\
    \quad played in IWS          & $+0.23$ & $+0.13$ & $+0.14$ & $+0.09$ \\
    \bottomrule
  \end{tabular*}
\end{table}

\begin{table}[t]
  \centering
  \caption{\textbf{Goal-conditioned planning success rate (\%)}. Goal 25 actions ahead, the same CEM planner for all models, 150 cases per task. LeWM: released weights, whose training data include frames of the evaluation episodes. DINO-WM: trained by us on the same training episodes as \method.}
  \label{tab:planning}
  \vspace{-0.075in}
  \small
  \setlength{\tabcolsep}{3pt}
  \begin{tabular}{@{}lccc@{}}
    \toprule
    Model & PushT & Cube & Reacher \\
    \midrule
    LeWM~\cite{maes2026lewm}            & 67.3 & 49.3 & 23.3 \\
    DINO-WM~\cite{zhou2024dinowm} (RGB) & 65.3 & 59.3 & 44.7 \\
    \midrule
    \method (ours)                      & \textbf{82.0} & \textbf{69.3} & \textbf{61.3} \\
    \bottomrule
  \end{tabular}
\end{table}

\subsection{Real-time planning}
\label{sec:realtime}

\method is also fast enough to replace the learned policy with search at every decision, without any policy training. We run CEM~\cite{rubinstein1999cem} in the latents of \method toward latents recorded as the puck enters the opponent's goal. Each decision refines $K=64$ action sequences, each $F=40$ frames (0.67\,s) long, over $R=2$ rounds, which takes
\begin{equation}
  t_\text{plan} \approx \frac{K R F}{\nu} = \frac{64 \cdot 2 \cdot 40}{\nu},
  \label{eq:plan_time}
\end{equation}
where $\nu$ is the throughput at 64 environments (\cref{fig:throughput}). For \method, $\nu = 1.15\times10^5$ steps/s gives 44\,ms, under the 67\,ms per decision; for IWS, $\nu = 584$ steps/s gives 8.8\,s, and even a single 40-frame rollout takes 83\,ms, so IWS cannot plan in real time at this horizon. On the real table, playing the left arm, the planner wins 15 of 20 games against the IWS PPO policy at 32M steps and 4 of 20 against the \method policy at 32M steps.

\subsection{Goal-conditioned planning}
\label{sec:planning}

\paragraph{Setup.}
Planning needs latent distances that reflect progress toward a goal. Following DINO-WM~\cite{zhou2024dinowm} and LeWM~\cite{maes2026lewm}, we use PushT~\cite{florence2021ibc,chi2023diffusionpolicy}, Cube from OGBench~\cite{park2025ogbench}, and Reacher, with the datasets released with LeWM and the environments of stable-worldmodel~\cite{maes2026swm}. All models plan with the same CEM~\cite{rubinstein1999cem}, which searches for the actions whose predicted latent is closest to that of a goal image 25 raw actions ahead. For \method, predicted and goal slots are compared one by one without matching (\cref{sec:method_perception}). The plan is executed without replanning, on 150 cases per task.

\paragraph{Baselines.}
LeWM~\cite{maes2026lewm} trains a joint-embedding world model end to end from pixels without reconstruction. We use its released weights. Its public training code splits the data at random over sliding windows, not episodes, so these weights have very likely been trained on frames of our evaluation episodes, which can only help LeWM. DINO-WM~\cite{zhou2024dinowm} predicts frozen DINOv2~\cite{oquab2024dinov2} patch features. Its released checkpoints use proprioception and cover only PushT of our tasks, so we train it with its released recipe on the same data and training episodes as \method, from RGB only.

\paragraph{Results.}
As shown in \cref{tab:planning}, \method has the highest success rate on all three tasks. We observe the largest gains on PushT ($+14.7$ points over LeWM) and Reacher ($+16.6$ points over DINO-WM). We hypothesize that, since slot order is consistent across frames, a slot-wise comparison between predicted and goal slots measures the distance of each object to its goal, yielding a more informative planning cost than a single embedding or a grid of patch features. On Cube, where 54 of the 150 cases are already solved at initialization, \method improves over DINO-WM by 10.0 points. Interestingly, \method plans well long before training converges, outperforming both baselines on PushT after only 200 epochs (a third of its schedule) and on Reacher after 60 epochs. On granular manipulation with replanning, it gets closer to the goal than DINO-WM, as shown in \appref{app:planning}.

\subsection{Slots as a backbone for behavior cloning}
\label{sec:bc}

We replace the frozen DINOv2 patch tokens ($256\times384$ per frame) of Patch Policy~\cite{zhou2026patchpolicy}, a Transformer policy with a VQ-BeT~\cite{lee2024vqbet} action head, with \method slots ($N\times256$ per frame) and keep the head, data, and evaluation unchanged. A few slots per frame outperform the 256 DINOv2 tokens: three slots on PushT (0.714 against 0.69 final coverage) and five on BlockPush (1.73 against 1.20 blocks placed out of 2), and \method is well ahead of DynaMo~\cite{cui2024dynamo}, the other encoder trained on in-domain data with a dynamics objective, on all three tasks. On two-cube stacking, where our encoder was trained on single-cube frames, the generic encoders are ahead. The setup and full results are in \appref{app:bc}.

\subsection{Extension to 3D world modeling}
\label{sec:3d}

\begin{figure*}[t]
  \centering
  \includegraphics[width=\linewidth]{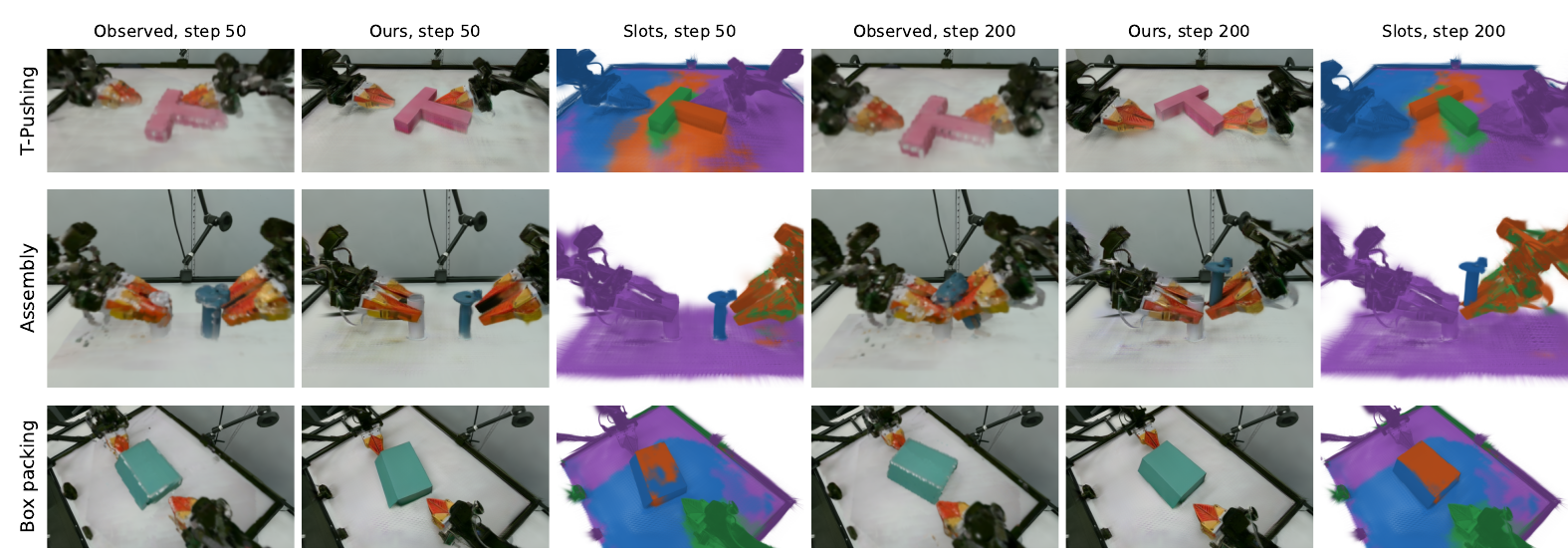}
  \vspace{-0.25in}
  \caption{\textbf{Open-loop 3D predictions} on three tasks of the 3D World Simulator dataset~\cite{wang2026hybrid} (one validation episode each, 4 slots). From a few real frames, \method is rolled out with the recorded actions for 200 steps; we show steps 50 and 200 from a virtual camera $25^\circ$ above a recorded front camera. \emph{Observed}: the recorded 3D scene (fused voxels and their colors). \emph{Ours}: the predicted scene drawn by the image head. \emph{Slots}: the same Gaussians colored by the slot that wins each voxel.}
  \label{fig:3d}
  \vspace{-0.1in}
\end{figure*}

\begin{table}[t]
  \centering
  \caption{\textbf{3D world modeling}, the metrics of Table~1 of \cite{wang2026hybrid}, per task and their mean: 200-step open-loop rollouts, averaged over the horizon and the same 10 validation episodes per task. Both models are evaluated with the same code: \method (4 slots) and the model released by \cite{wang2026hybrid} for each task (3DWS).}
  \label{tab:3d}
  \vspace{-0.1in}
  \small
  \setlength{\tabcolsep}{3pt}
  \resizebox{\linewidth}{!}{\begin{tabular}{@{}llccccc@{}}
    \toprule
    Task & Model & PSNR$\uparrow$ & LPIPS$\downarrow$ & Abs Rel$\downarrow$ & $\delta_{1.25}\uparrow$ & CD$\downarrow$ \\
    \midrule
    \multirow{2}{*}{Cloth} & 3DWS~\cite{wang2026hybrid} & 20.78 & 0.386 & \textbf{0.035} & \textbf{0.974} & \textbf{3.01} \\
                           & \method & \textbf{22.26} & \textbf{0.287} & 0.053 & 0.966 & 3.48 \\
    \midrule
    \multirow{2}{*}{T-Pushing} & 3DWS~\cite{wang2026hybrid} & \textbf{23.51} & 0.310 & \textbf{0.020} & \textbf{0.987} & \textbf{4.39} \\
                               & \method & 22.67 & \textbf{0.290} & 0.034 & 0.963 & 5.00 \\
    \midrule
    \multirow{2}{*}{Assembly} & 3DWS~\cite{wang2026hybrid} & 21.63 & 0.440 & 0.072 & 0.941 & \textbf{2.98} \\
                              & \method & \textbf{22.79} & \textbf{0.297} & \textbf{0.063} & \textbf{0.942} & 3.12 \\
    \midrule
    \multirow{2}{*}{Box packing} & 3DWS~\cite{wang2026hybrid} & 20.32 & 0.350 & \textbf{0.022} & \textbf{0.982} & \textbf{4.05} \\
                                 & \method & \textbf{21.59} & \textbf{0.298} & 0.040 & 0.961 & 6.27 \\
    \midrule
    \multirow{2}{*}{Mean} & 3DWS~\cite{wang2026hybrid} & 21.56 & 0.371 & \textbf{0.037} & \textbf{0.971} & \textbf{3.61} \\
                          & \method & \textbf{22.33} & \textbf{0.293} & 0.047 & 0.958 & 4.47 \\
    \bottomrule
  \end{tabular}}
  \vspace{-0.1in}
\end{table}

\begin{table}[t]
  \centering
  \caption{\textbf{3D throughput}, frames per second on one RTX~5090 (bf16, compiled, best batch size), for the dynamics alone and for a step that also decodes the voxel grid of the frame. Measured on the cloth models; T-Pushing and assembly use smaller grids.}
  \label{tab:3d_speed}
  \vspace{-0.1in}
  \small
  \begin{tabular}{@{}lcc@{}}
    \toprule
    Model & Dynamics$\uparrow$ & With decoding$\uparrow$ \\
    \midrule
    3DWS~\cite{wang2026hybrid} & 366 & 111 \\
    \method & \textbf{255k} & \textbf{213} \\
    \bottomrule
  \end{tabular}
  \vspace{-0.1in}
\end{table}

\method is not tied to images. We apply it to 3D scenes from the dataset of \cite{wang2026hybrid}, in which two robot arms manipulate a cloth, push a T-shaped block, assemble parts, or pack boxes, recorded by several RGB-D cameras. Each frame is a grid of occupancy and color fused from the cameras ($128\times64\times128$ voxels for cloth, as many for box packing, and half as many for T-Pushing and assembly), a 3D convolutional encoder replaces the image encoder, and each slot decodes its own occupancy and color; Slot Attention, the hypersphere, and the dynamics are unchanged from the 2D model, with a history of 4 frames. To compare with \cite{wang2026hybrid} in image space, an image head turns every occupied voxel into 16 Gaussians from the decoder features at that voxel, which are splatted into the recorded cameras~\cite{kerbl20233dgs}. The whole model is trained end to end with the voxel, consistency, image, and depth losses. Architecture, training, and evaluation details are in \appref{app:3d}.

We use the metrics of Table~1 of \cite{wang2026hybrid}, whose exact protocol is not specified. Both models are rolled out open loop for 200 steps from frame 8 of each validation episode, after a short real history, and scored every 10 steps on PSNR and LPIPS of the recorded camera images, depth error (Abs Rel and $\delta<1.25$) of the rendered depth, and Chamfer distance (CD) in millimeters between the predicted Gaussians and the observed point cloud. We omit the object Chamfer distance of \cite{wang2026hybrid}, as it requires knowing which Gaussians belong to the annotated object. \cite{wang2026hybrid} obtains this from a class head trained with object labels, lifted to 3D from 2D segmentation masks. \method uses the labels only to up-weight the object in its voxel and image losses; no loss ties the object to a slot, so its slots need not coincide with the annotated object. We run the released model of \cite{wang2026hybrid} for each task through the same evaluation code, on the same episodes and frames. Both models draw their prediction over the scanned room of the dataset: \method with room colors learned together with its image head, and \cite{wang2026hybrid} with the per-camera color correction of its release, as its learned background is not released. As shown in \cref{tab:3d}, \method renders better images on every task by LPIPS, and on cloth, assembly, and box packing also by PSNR; on assembly its depth is also more accurate. The dense latent of \cite{wang2026hybrid} gives more accurate depth on cloth, T-Pushing, and box packing and a lower scene Chamfer distance on all four tasks. \method thus reaches comparable accuracy with a much smaller latent: 4 slots of 256 dimensions per frame, about $1000\times$ smaller than the $8\times64\times32\times64$ latent grid of \cite{wang2026hybrid} on cloth. As a result, the dynamics of \method run about $700\times$ faster than those of \cite{wang2026hybrid}, and a step that also decodes the voxel grid is $1.9\times$ faster (\cref{tab:3d_speed}). \Cref{fig:3d} shows that rollouts remain coherent over 200 steps and that the slots largely separate the arms, the table, and the manipulated object.

\subsection{Ablations}
\label{sec:ablations}

\begin{table}[t]
  \centering
  \caption{\textbf{Ablations on T-Pushing}, one design choice replaced at a time. Every model is trained for 1000 epochs and rolled out from 4 frames (the model of \cref{tab:iws} is trained for 2000).}
  \label{tab:abl_main}
  \vspace{-0.075in}
  \small
  \setlength{\tabcolsep}{4pt}
  \begin{tabular}{@{}lccc@{}}
    \toprule
    Variant & PSNR & SSIM & LPIPS \\
    \midrule
    \method (ours)                         & 28.82 & 0.924 & 0.120 \\
    \quad LayerNorm instead of the sphere  & 26.35 & 0.894 & 0.153 \\
    \quad Shared FiLM instead of per-slot  & 29.56 & 0.930 & 0.112 \\
    \quad MLP instead of Slot Attention    & 29.09 & 0.927 & 0.116 \\
    \bottomrule
  \end{tabular}
\end{table}

We replace one design choice at a time on T-Pushing, training each model for 1000 epochs (\cref{tab:abl_main}). Replacing unit normalization with LayerNorm reduces rollout PSNR from 28.82 to 26.35 dB despite nearly identical single-frame reconstruction. A shared action signal and an MLP in place of Slot Attention reach similar or slightly higher frame-averaged scores, but these metrics hardly register errors in how objects interact. In the rollouts of both variants, objects overlap when they should not, for example the T and a gripper passing through each other, which the default avoids. On air hockey, the decoder masks show what each slot holds: 91\% of the orange robot's arm lies in the slot of its mallet, while the blue robot's arm is shared between its mallet's slot and the table slot. Moreover, each robot's action influences the slots containing that robot seven to ten times more strongly than the slot of the other mallet. Removing slot competition or training in two stages yields similar PSNR, but objects are no longer assigned to individual slots and predicted contacts become less accurate. \Appref{app:ablations} shows these rollouts and the routing analysis, and reports every variant, all four bimanual tasks, and the number of slots.

%% file: sec/5_conclusion.tex
\section{Conclusion}
\label{sec:conclusion}
We present \method, an object-centric world model that jointly learns compact object slots and action-conditioned residual dynamics on the unit hypersphere. We show that our method outperforms prior world models in long-horizon video prediction on real robot data, and that it supports fast RL in imagination, goal-conditioned planning, and behavior cloning, and that it extends to 3D scenes. \method is particularly well suited for training real robot policies as it reduces training from hours to seconds compared to prior work, and remains accurate over long horizons.

%% file: sec/appendix.tex
\Suppname provides (1) implementation details (\cref{app:implementation}); (2) reconstruction quality, the prediction error at every step of a rollout, and puck tracking on air hockey (\cref{app:results}); (3) the ablations and the action routing the model learns (\cref{app:ablations}); (4) every throughput measurement, by precision and kernel setting and in the browser (\cref{app:throughput}); (5) planner settings and further planning results, including granular manipulation (\cref{app:planning}); (6) the behavior-cloning setup and results (\cref{app:bc}); (7) every comparison of the air hockey policies and the details of the real-time planner (\cref{app:rl_h2h,app:realtime}); (8) a description of the accompanying videos (\cref{app:videos}); (9) the setup of the 3D experiments (\cref{app:3d}); (10) limitations (\cref{app:limitations}); and (11) a statement on broader impact (\cref{app:impact}).

\section{Implementation details}
\label{app:implementation}

In this section, we provide the implementation details of \method and of the experiments in the main paper.

\paragraph{Architecture and training.} Frames are $128\times128$. The encoder has four $5\times5$ convolutional layers with 64 channels, the first with stride 2, giving $M = 64\times64$ tokens of dimension $d=64$. Slot Attention uses $N=4$ slots of dimension $D=256$, 3 iterations and 4 heads. The decoder broadcasts each slot onto an $8\times8$ grid and upsamples it with four stride-2 transposed convolutions ($5\times5$, 128 channels). The dynamics model uses a history of $H=4$ steps and 7 Transformer layers of width 384 with 8 heads, feed-forward width 1536 and dropout 0.1; the action MLP $g$ has hidden widths 64 and 256. The full model has 17.5M parameters. We train on clips of $T=20$ frames with $\lambda=1$ and $\sigma=0.01$, using AdamW~\cite{loshchilov2019adamw} with learning rate $10^{-3}$, weight decay $0.005$, 5k warm-up steps followed by cosine decay, and bfloat16 mixed precision. Gradients are clipped to norm 1, and a step is skipped if its gradient norm exceeds ten times the running average of the norm (and at least 10). The video-prediction models of \cref{tab:iws} use the squared-error reconstruction loss only ($\mu=0$), except on Mug Grasping. The T-Pushing model is trained with batch size 16 for 2000 epochs, and we report the checkpoint with the lowest validation loss (epoch 1919, about 707k steps). Our released configuration adds the perceptual term ($\mu=0.1$, LPIPS with VGG features).

\paragraph{Bimanual tasks.} The action at each step is the next end-effector target, computed by forward kinematics from the recorded joint commands: the planar position of both arms for T-Pushing and Pile Sweeping (4-D), the position and gripper state of one arm for Mug Grasping (4-D), and the same for both arms for Rope Routing (8-D). \method uses $N=4$, 5, 5, and 6 slots on T-Pushing, Rope Routing, Mug Grasping, and Pile Sweeping, and is trained for 1000 epochs on each task and for 2000 on T-Pushing, with the squared-error reconstruction loss only. The exception is Mug Grasping, which uses the released configuration: 1000 epochs with the perceptual term ($\mu=0.1$).

\paragraph{Air hockey.} The air hockey model uses $N=4$ slots and a longer history, $H=10$, so its dynamics attends over 40 tokens instead of 16. It takes the $72\times128$ table region as input and is trained on clips of $T=50$ frames with $\lambda=0.3$ and the squared-error reconstruction loss only.
For this input the encoder gives $36\times64$ tokens and the decoder broadcasts each slot onto a $5\times8$ grid. The 500 training rallies give 15,000 clips (one every 40 frames). The model predicts two steps ahead from histories of at least 3 frames and is trained for 369k steps with batch size 128 on four H200 GPUs. Every air hockey experiment in this paper (video prediction, throughput, RL, and planning) uses this model.

\paragraph{PPO.} The air hockey policies use $\gamma=0.995$ and GAE $\lambda=0.9025$ ($0.95^2$, the same time span as $\lambda=0.95$ at 30\,Hz).

\section{Additional results}
\label{app:results}

In this section, we provide additional results on long-horizon video prediction.

\subsection{Reconstruction quality}
\label{app:recon}

\Cref{tab:app_recon} reports the per-frame reconstruction quality of the models of \cref{tab:abl_perception}.

\begin{table*}[h]
  \centering
  \caption{\textbf{Per-frame reconstruction} (encode and decode each frame, no dynamics) for the models of \cref{tab:abl_perception}, on the same 10 validation episodes.}
  \label{tab:app_recon}
  \small
  \setlength{\tabcolsep}{5pt}
  \resizebox{\linewidth}{!}{\begin{tabular}{@{}lcccccccccccc@{}}
    \toprule
    & \multicolumn{3}{c}{T-Pushing} & \multicolumn{3}{c}{Rope Routing} & \multicolumn{3}{c}{Mug Grasping} & \multicolumn{3}{c}{Pile Sweeping} \\
    \cmidrule(lr){2-4}\cmidrule(lr){5-7}\cmidrule(lr){8-10}\cmidrule(lr){11-13}
    Perception & PSNR$\uparrow$ & SSIM$\uparrow$ & LPIPS$\downarrow$ & PSNR$\uparrow$ & SSIM$\uparrow$ & LPIPS$\downarrow$ & PSNR$\uparrow$ & SSIM$\uparrow$ & LPIPS$\downarrow$ & PSNR$\uparrow$ & SSIM$\uparrow$ & LPIPS$\downarrow$ \\
    \midrule
    MLP                   & 35.43 & 0.971 & 0.064 & \textbf{33.31} & \textbf{0.950} & \textbf{0.097} & \textbf{33.12} & \textbf{0.940} & \textbf{0.099} & \textbf{33.94} & \textbf{0.942} & \textbf{0.087} \\
    Slot Attention (ours) & \textbf{36.23} & \textbf{0.978} & \textbf{0.052} & 33.01 & 0.948 & \textbf{0.097} & 31.11 & 0.919 & 0.118 & 32.65 & 0.933 & 0.098 \\
    \bottomrule
  \end{tabular}}
\end{table*}

\subsection{Error versus horizon}
\label{app:horizon}

\begin{figure*}[t]
  \centering
  \includegraphics[width=\linewidth]{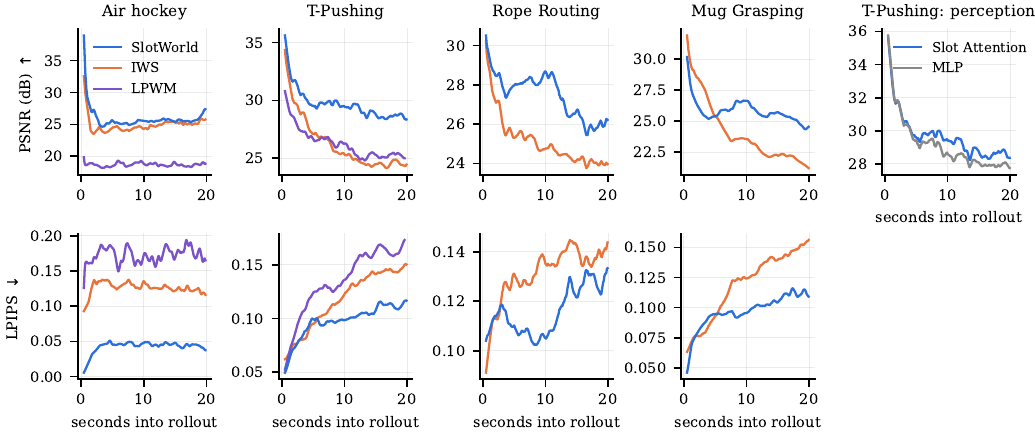}
  \caption{\textbf{Error versus horizon.} PSNR (top) and LPIPS (bottom) at each predicted frame, averaged over 10 validation episodes, with the protocol of \cref{tab:iws} (moving average over 5 frames, 25 on air hockey). Right: Slot Attention against the MLP encoder on T-Pushing (the models of \cref{sec:ablations}). LPWM curves are shown for air hockey and T-Pushing.}
  \label{fig:horizon}
\end{figure*}

\Cref{fig:horizon} shows the error at each step of the open-loop rollouts of \cref{tab:iws}, averaged over the 10 validation episodes. On T-Pushing and Rope Routing, \method has the higher PSNR at every step, and the gap to IWS opens within the first seconds of the rollout. On Mug Grasping, IWS has the higher PSNR for the first 4.5\,s and \method afterwards, and \method has the lower LPIPS except between about 1.5 and 5\,s. On air hockey, the LPIPS of \method stays at about a third of that of IWS over the whole 20\,s rally. LPWM is behind \method on both tasks where its curve is shown. In the right panel, Slot Attention and the MLP encoder match for the first 5\,s on T-Pushing, after which the MLP falls behind.

\subsection{Puck tracking on air hockey}
\label{app:puck}

Frame-averaged metrics are largely insensitive to the position of a single small object, yet on air hockey the puck decides the rally. We therefore track the puck in the rollouts of \cref{tab:iws}, \ie, the same 10 validation rallies, with 10 conditioning frames and 1,190 predicted frames at 60\,Hz. Specifically, a color-based detector locates the puck in each real and predicted frame: it thresholds dark pixels, removes thin structures (the arms) with a morphological opening, discards components that touch the orange or blue cap of a mallet, and keeps the most compact remaining component whose size and shape match the puck, a disc about 9\,px wide in the $72\times128$ frame. Frames in which no puck is detected in the real image, mostly because the puck touches a mallet, are skipped for all models, which leaves about 70\% of the frames. We count a predicted frame as correct if a puck is detected within 8\,px of the real one; a frame without a detected puck counts as a miss.

As shown in \cref{tab:puck}, \method and IWS are equally accurate during the first second. In the second second, \method remains within 8\,px in 49\% of frames, compared to 11\% for IWS. Beyond that, the rallies diverge for every model, since a single missed bounce changes the remainder of a rally. Notably, the models differ in what they predict from then on: \method keeps a puck in play in 86\% of frames after 5\,s, whereas the puck of IWS has disappeared from more than half of them, and LPWM almost never renders a puck. \method follows the real puck longer than IWS in 7 of the 10 rallies.

\begin{table}[h]
  \centering
  \caption{\textbf{Puck tracking on real air hockey}, on the rollouts of \cref{tab:iws} (10 validation rallies). Top: share of frames in which the predicted puck is within 8\,px of the real one, by time into the rollout. Bottom: median position error in the second second, and share of frames after 5\,s in which the prediction contains a puck.}
  \label{tab:puck}
  \small
  \setlength{\tabcolsep}{5pt}
  \begin{tabular}{@{}lccc@{}}
    \toprule
    & \method & IWS & LPWM \\
    \midrule
    Within 8\,px, 0--1\,s (\%)   & \textbf{97} & 96 & 0 \\
    Within 8\,px, 1--2\,s (\%)   & \textbf{49} & 11 & 0 \\
    \midrule
    Median error, 1--2\,s (px)$\downarrow$ & \textbf{7.9} & 17.0 & 57 \\
    Puck present after 5\,s (\%)           & \textbf{86} & 41 & 6 \\
    \bottomrule
  \end{tabular}
\end{table}

\section{Ablations}
\label{app:ablations}

We ablate the perception module on all four bimanual tasks, and slot normalization and action conditioning on T-Pushing, with the protocol of \cref{sec:video}; \cref{tab:abl_main} in the main text summarizes them. On T-Pushing, the default in \cref{tab:abl_norm,tab:abl_action} is the model of \cref{tab:abl_main}, trained for 1000 epochs like the variants and rolled out from 4 frames, so every row is matched. It is not the 2000-epoch model of \cref{tab:iws}, which reaches 29.71 / 0.931 / 0.098.

\begin{figure*}[t]
  \centering
  \includegraphics[width=\linewidth]{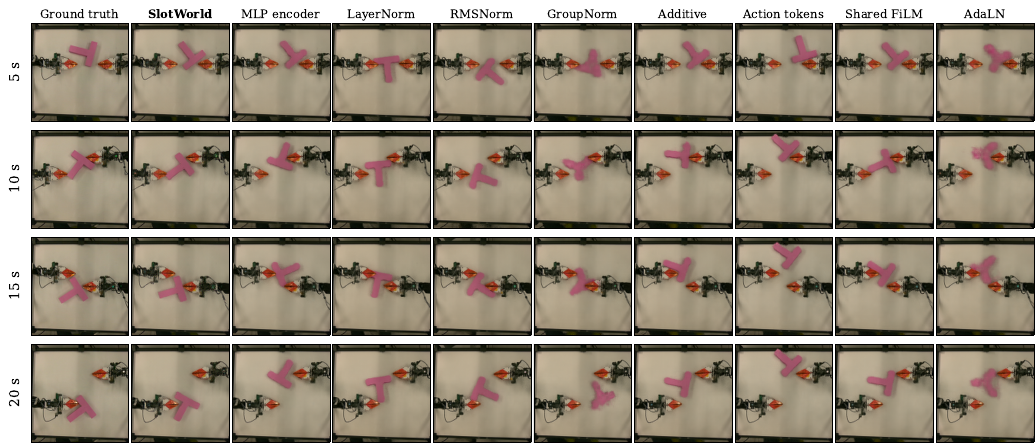}
  \caption{\textbf{Example rollouts on T-Pushing} (validation episode 1), predicted from one input frame and the recorded actions.}
  \label{fig:abl_rollouts}
\end{figure*}

\paragraph{Qualitative comparison.}
\Cref{fig:abl_rollouts} shows rollouts of \method and of every variant on a validation episode in which the T is pushed across the table. The variants are the models of \cref{tab:abl_main,tab:abl_norm,tab:abl_action}. As shown in \cref{fig:abl_rollouts}, \method follows the T to its final position over the whole 20\,s. The MLP encoder and shared FiLM fail in the same way. Between 10 and 15\,s the left gripper pushes the T down and to the left; in their rollouts the gripper passes through the T, which overlaps the gripper at 15\,s and is left behind near the top of the table at 20\,s, whereas \method keeps the T in contact with the gripper. The variants with additive and token conditioning also keep the T rigid but lose its pose within 10 to 15\,s. Among the normalization variants, LayerNorm and RMSNorm also lose the pose of the T, and GroupNorm loses its shape as well, as does AdaLN. The matched frame-averaged numbers are given in the tables below.

\paragraph{Slot Attention keeps objects consistent over long rollouts.}
An MLP that outputs the same number of slots reaches similar frame-averaged metrics (\cref{tab:abl_perception}); at matched training on T-Pushing it is 0.3\,dB above the default (\cref{tab:abl_main}). Against the longer-trained model of \cref{tab:iws}, its predictions degrade faster. On T-Pushing, the two models match over the first 50 steps, after which the MLP falls 0.6--0.7\,dB behind. We think grouping the features into slots by attention keeps each object in its own slot, which limits drift over a long rollout.

\paragraph{Fixing the slot norm keeps rollouts stable.}
Every normalization reconstructs single frames well, but only the projection onto the unit hypersphere also predicts well; learned normalization layers lose 2 to 3\,dB (\cref{tab:abl_norm}). Even RMSNorm, which differs from our projection only by a learned gain, falls behind, which suggests that a learnable scale lets predicted slots drift during rollouts. Without normalization, training diverges.

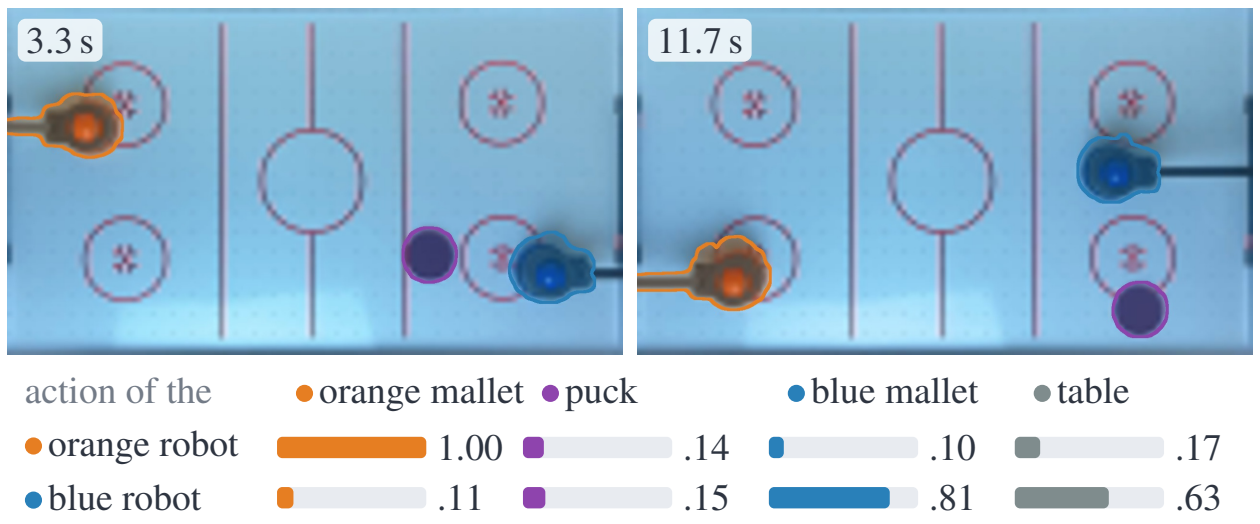
\begin{figure}[t]
  \centering
  \resizebox{\linewidth}{!}{\input{figures/slots_tikz}}
  \caption{\textbf{Slots and action routing on real air hockey.} Top: two moments of a validation rally, with the region of each object slot outlined; a slot holds the same object in both. Bottom: how strongly the FiLM scale and shift of each slot respond to the action of each robot, relative to the strongest response.}
  \label{fig:slots}
\end{figure}

\paragraph{Action conditioning.}
At matched training, the way the action enters the dynamics changes the frame metrics little (\cref{tab:abl_action}): all schemes are within 1.2\,dB. Shared FiLM is 0.7\,dB above slot-routed FiLM, additive conditioning and action tokens match it, and AdaLN is 0.4\,dB below. What per-slot routing changes is where the action goes. A shared FiLM applies the same scale and shift to every slot, so by construction it cannot direct an action to the slot that holds the robot. With routing, each robot's action reaches the slot of its own mallet seven to ten times more strongly than the slot of the other mallet (\cref{fig:slots}), which we examine next.

\paragraph{What the routing learns.}
\label{app:routing}
\Cref{fig:slots} looks at the routing the air hockey model has learned. For every slot we measure how strongly its FiLM scale and shift (\cref{eq:film}) respond to the action of one robot: the norm of their Jacobian with respect to the two action dimensions of that robot, scaled by the standard deviation of these dimensions and averaged over 512 actions of the validation set. The orange robot's action reaches the slot of its own mallet ten times more strongly than the slot of the other mallet, and the blue robot's action seven times. The puck slot receives little from either action. The blue robot's action also reaches the table slot, and the masks show why. In one validation rally, 91\% of the orange robot's arm lies in the slot of its mallet, while the blue robot's arm is split: 33\% lies in the slot of its mallet and 63\% in the table slot (\cref{tab:arm}). The action therefore follows each robot into the slots that hold it, also where the decomposition is not one object per slot.

\begin{table}[t]
  \centering
  \caption{\textbf{Share of each robot's arm held by each slot}: mean slot mask over the arm pixels within 10 columns of the table edge on that robot's side, on every tenth frame of one validation rally. Arm pixels are those at least 60 gray levels darker than the median frame.}
  \label{tab:arm}
  \small
  \setlength{\tabcolsep}{4pt}
  \begin{tabular}{@{}lcccc@{}}
    \toprule
    Arm of the & Orange mallet & Puck & Blue mallet & Table \\
    \midrule
    orange robot & \textbf{0.91} & 0.01 & 0.01 & 0.06 \\
    blue robot   & 0.02 & 0.01 & 0.33 & \textbf{0.63} \\
    \bottomrule
  \end{tabular}
\end{table}

\begin{table}[t]
  \centering
  \caption{\textbf{Number of slots, slot competition, and two-stage training} on T-Pushing. \emph{Two-stage} trains the encoder and decoder for 500 epochs with the reconstruction loss alone, freezes them, and trains the dynamics for 500 more. \emph{Cross-attention} keeps the learned slot queries, projections and three weight-tied iterations of Slot Attention, but takes the softmax over input features instead of over slots, so slots do not compete for features, and updates the slots with a residual projection and MLP instead of a GRU, at the same parameter count. All rows use the released configuration (1000 epochs, batch size 16, with the perceptual loss) and the protocol of \cref{tab:iws}, so the 4-slot row differs from the 2000-epoch model reported there. }
  \label{tab:abl_slots}
  \small
  \setlength{\tabcolsep}{4pt}
  \resizebox{\linewidth}{!}{\begin{tabular}{@{}llccc@{}}
    \toprule
    Perception & Slots $N$ & PSNR$\uparrow$ & SSIM$\uparrow$ & LPIPS$\downarrow$ \\
    \midrule
    Slot Attention & 1 & 27.78 & 0.903 & 0.108 \\
    Slot Attention & 2 & 28.32 & 0.915 & 0.094 \\
    Slot Attention & 3 & 28.44 & 0.920 & 0.095 \\
    Slot Attention (ours) & 4 & 28.17 & 0.917 & 0.098 \\
    Slot Attention & 5 & 28.73 & 0.921 & 0.082 \\
    Slot Attention & 6 & \textbf{29.17} & \textbf{0.924} & \textbf{0.080} \\
    \midrule
    Cross-attention, no competition & 4 & 29.00 & 0.921 & 0.086 \\
    Slot Attention, two-stage training & 4 & 28.14 & 0.913 & 0.099 \\
    \bottomrule
  \end{tabular}}
\end{table}

\paragraph{Number of slots, slot competition, and two-stage training.}
\Cref{tab:abl_slots} varies the number of slots from 1 to 6, replaces Slot Attention's competition over slots with plain cross-attention, and trains the model in two stages instead of end to end. A single slot is clearly the worst: everything shares one slot, and both reconstruction and prediction suffer. From two slots on the differences are small: two, three and four slots are within 0.3\,dB of each other, and five and six slots are 0.6 and 1.0\,dB above four. Cross-attention without competition is 0.8\,dB above Slot Attention with the same four slots, and two-stage training matches end-to-end training.

These frame-averaged metrics do not show how each model divides the scene. In the slot masks we inspected, both the model trained end to end and the two-stage model keep the T in a slot of its own. Trained end to end, most of the background falls into one slot. With two-stage training, where the frozen slots were never shaped by the dynamics, the background is divided about evenly between two slots. We did not measure how these differences affect the predicted contacts, and on T-Pushing they do not show in the pixel metrics. For the cross-attention variant we report the metrics only.

\begin{table*}[t]
  \centering
  \caption{\textbf{Slot Attention against an MLP} that maps the encoder features to the same number of slots; the dynamics and decoder are unchanged. Protocol of \cref{tab:iws}; parameters for T-Pushing. All models are trained for 1000 epochs. The Mug Grasping model of \cref{tab:iws} is a different one, trained with the released configuration. With 4 slots instead of 5 on Rope Routing, \method reaches 27.72 / 0.898 / 0.117. Reconstruction in \cref{app:recon}.}
  \label{tab:abl_perception}
  \small
  \setlength{\tabcolsep}{5pt}
  \resizebox{\linewidth}{!}{\begin{tabular}{@{}lccccccccccccc@{}}
    \toprule
    & & \multicolumn{3}{c}{T-Pushing} & \multicolumn{3}{c}{Rope Routing} & \multicolumn{3}{c}{Mug Grasping} & \multicolumn{3}{c}{Pile Sweeping} \\
    \cmidrule(lr){3-5}\cmidrule(lr){6-8}\cmidrule(lr){9-11}\cmidrule(lr){12-14}
    Perception & Params & PSNR$\uparrow$ & SSIM$\uparrow$ & LPIPS$\downarrow$ & PSNR$\uparrow$ & SSIM$\uparrow$ & LPIPS$\downarrow$ & PSNR$\uparrow$ & SSIM$\uparrow$ & LPIPS$\downarrow$ & PSNR$\uparrow$ & SSIM$\uparrow$ & LPIPS$\downarrow$ \\
    \midrule
    MLP                        & 22.7M & 28.78 & 0.923 & 0.120 & 27.27 & 0.891 & 0.119 & \textbf{26.76} & \textbf{0.862} & \textbf{0.128} & 30.15 & \textbf{0.905} & \textbf{0.104} \\
    \midrule
    Slot Attention (ours)      & 17.5M & \textbf{29.71} & \textbf{0.931} & \textbf{0.098} & \textbf{27.51} & \textbf{0.893} & \textbf{0.116} & 26.26 & 0.853 & 0.145 & \textbf{30.20} & 0.902 & 0.105 \\
    \bottomrule
  \end{tabular}}
\end{table*}

\begin{table}[t]
  \centering
  \caption{\textbf{Slot normalization} on T-Pushing. Each variant replaces the $\ell_2$ projection everywhere it is used. Learned layers are rescaled to norm $\approx1$ and use the hyperparameters tuned for $\ell_2$. All models are trained for 1000 epochs and rolled out from 4 frames. Bold: best.}
  \label{tab:abl_norm}
  \small
  \setlength{\tabcolsep}{3pt}
  \resizebox{\linewidth}{!}{\begin{tabular}{@{}lcccccc@{}}
    \toprule
    & \multicolumn{3}{c}{Prediction} & \multicolumn{3}{c}{Reconstruction} \\
    \cmidrule(lr){2-4}\cmidrule(lr){5-7}
    Slot normalization & PSNR$\uparrow$ & SSIM$\uparrow$ & LPIPS$\downarrow$ & PSNR$\uparrow$ & SSIM$\uparrow$ & LPIPS$\downarrow$ \\
    \midrule
    None                                & \multicolumn{6}{c}{training diverges} \\
    LayerNorm                           & 26.35 & 0.894 & 0.153 & \textbf{36.17} & \textbf{0.975} & \textbf{0.055} \\
    RMSNorm                             & 25.86 & 0.891 & 0.166 & 36.02 & 0.974 & 0.059 \\
    GroupNorm (32 groups)               & 26.80 & 0.903 & 0.165 & 33.65 & 0.955 & 0.091 \\
    \midrule
    Unit hypersphere (ours)             & \textbf{28.82} & \textbf{0.924} & \textbf{0.120} & 36.16 & \textbf{0.975} & 0.059 \\
    \bottomrule
  \end{tabular}}
\end{table}

\begin{table}[t]
  \centering
  \caption{\textbf{Action conditioning} on T-Pushing. Only the way the action enters the dynamics changes. All models are trained for 1000 epochs and rolled out from 4 frames. Bold: best.}
  \label{tab:abl_action}
  \small
  \setlength{\tabcolsep}{4pt}
  \resizebox{\linewidth}{!}{\begin{tabular}{@{}llccc@{}}
    \toprule
    Conditioning & Per-slot & PSNR$\uparrow$ & SSIM$\uparrow$ & LPIPS$\downarrow$ \\
    \midrule
    Additive (MLP)                     & \ding{55}    & 28.88 & 0.924 & 0.122 \\
    Action tokens                      & \ding{55}    & 28.82 & 0.924 & 0.118 \\
    Shared FiLM~\cite{perez2018film}   & \ding{55}    & \textbf{29.56} & \textbf{0.930} & \textbf{0.112} \\
    AdaLN~\cite{peebles2023dit}        & \ding{55}    & 28.38 & 0.919 & 0.141 \\
    \midrule
    Slot-routed FiLM (ours)            & \ding{51}    & 28.82 & 0.924 & 0.120 \\
    \bottomrule
  \end{tabular}}
\end{table}

\section{Throughput measurements}
\label{app:throughput}

\Cref{tab:throughput} lists the measurements behind \cref{fig:throughput}.

\begin{table}[t]
  \centering
  \caption{\textbf{World model throughput} in environment steps per second on one RTX 5090 (air hockey models). Dynamics: next latent state only; with decoding: also the $72\times128$ frame. Each model in its fastest setting at each point (\cref{tab:throughput_settings}): IWS in bf16 with \texttt{torch.compile} and CUDA graphs, LPWM with its official fp32 code. GFLOP per dynamics step at batch 1. $^\ddagger$At $128\times128$, since LPWM's code takes only square frames.}
  \label{tab:throughput}
  \small
  \setlength{\tabcolsep}{3pt}
  \resizebox{\linewidth}{!}{\begin{tabular}{@{}lccccc@{}}
    \toprule
    & & \multicolumn{2}{c}{Dynamics} & \multicolumn{2}{c}{With decoding} \\
    \cmidrule(lr){3-4}\cmidrule(lr){5-6}
    Model & GFLOP/step & 1 env & Peak (batch) & 1 env & Peak (batch) \\
    \midrule
    LPWM~\cite{daniel2026lpwm} & 1,430$^\ddagger$ & 28 & 28 (2) & 24 & 24 (1) \\
    IWS~\cite{wang2026iws}     & 68 & 483 & 640 (8) & 114 & 210 (32) \\
    \method                    & 1.0 & \textbf{9,224} & \textbf{201k} (512) & \textbf{5,569} & \textbf{22.8k} (256) \\
    \midrule
    \method{} / IWS & &19$\times$ & 315$\times$ & 49$\times$ & 109$\times$ \\
    \bottomrule
  \end{tabular}}
\end{table}

\paragraph{By precision and kernel setting.} \Cref{tab:throughput_settings} gives the throughput of every setting we measured, on the same RTX~5090. \emph{fp32} is eager PyTorch in single precision, the numerics of all our accuracy comparisons. \emph{bf16, compiled} uses autocast and \texttt{torch.compile}; \emph{CUDA graphs} additionally captures the whole step in one CUDA graph. \emph{fp16, RL path} is the dynamics implementation used for policy training, with half-precision matrix products. \emph{Fused kernels} runs a dynamics step as 30 fused Triton kernels and uses a fused decoder. \Cref{tab:throughput} reports the fastest setting at each point: fused kernels with one environment, the RL path at the peak without decoding, and the RL-path dynamics with the fused decoder at the peak with decoding. The speedup over IWS does not depend on these optimizations: in plain fp32, \method is 10$\times$ faster with one environment and 208$\times$ faster at the peak, and about 30$\times$ faster when every frame is decoded. In a single call, \method steps up to 65,536 environments on this GPU, IWS 256, and LPWM 64. Against fp32 on 128 real test windows, the fused dynamics deviates by $3.1\times10^{-6}$ on average ($6.4\times10^{-5}$ at most) in absolute value, and the fused decoder reproduces the fp32 image at 80.7\,dB PSNR.

\begin{table}[t]
  \centering
  \caption{\textbf{Throughput by setting} in environment steps per second on one RTX~5090, at 1, 8 and 64 environments and at the peak (number of environments in parentheses). Bold: the values reported in \cref{tab:throughput}. LPWM runs out of memory at 64 environments with decoding.}
  \label{tab:throughput_settings}
  \small
  \setlength{\tabcolsep}{3pt}
  \resizebox{\linewidth}{!}{\begin{tabular}{@{}llrrrr@{}}
    \toprule
    Model & Setting & 1 & 8 & 64 & Peak \\
    \midrule
    \multicolumn{6}{@{}l}{\emph{Dynamics}} \\
    \method & fp32                          & 1,211 & 7,273 & 27.4k & 37.9k (1,024) \\
    \method & bf16, compiled                & 1,226 & 9,193 & 67.9k & 103k (256) \\
    \method & bf16, compiled, CUDA graphs   & 4,234 & 19.1k & 70.7k & 104k (256) \\
    \method & fp16, RL path                 & 762 & 5,936 & 47.4k & 201k (1,024) \\
    \method & fp16, RL path, CUDA graphs    & 2,681 & 19.2k & 115k & \textbf{201k} (512) \\
    \method & fused kernels, CUDA graphs    & \textbf{9,224} & 31.7k & 60.6k & 68.9k (256) \\
    IWS & fp32                              & 124 & 166 & 166 & 182 (128) \\
    IWS & bf16, compiled                    & 426 & 634 & 582 & 636 (16) \\
    IWS & bf16, compiled, CUDA graphs       & \textbf{483} & 640 & 584 & \textbf{640} (8) \\
    LPWM & fp32                             & \textbf{28} & 25 & 24 & \textbf{28} (2) \\
    \midrule
    \multicolumn{6}{@{}l}{\emph{With decoding}} \\
    \method & fp32                          & 794 & 1,822 & 2,153 & 2,181 (256) \\
    \method & bf16, compiled                & 928 & 5,545 & 8,681 & 9,196 (256) \\
    \method & bf16, compiled, CUDA graphs   & 2,542 & 6,489 & 8,369 & 8,711 (256) \\
    \method & fp16 dynamics                 & 626 & 4,474 & 8,867 & 9,561 (256) \\
    \method & fp16 dynamics, CUDA graphs    & 1,950 & 6,579 & 8,816 & 9,052 (256) \\
    \method & fused kernels, CUDA graphs    & \textbf{5,569} & 14.8k & 18.4k & 19.0k (128) \\
    \method & fp16 dynamics, fused decoder  & 2,266 & 11.1k & 21.7k & \textbf{22.8k} (256) \\
    IWS & fp32                              & 25 & 62 & 65 & 71 (16) \\
    IWS & bf16, compiled                    & 60 & 188 & 203 & 209 (32) \\
    IWS & bf16, compiled, CUDA graphs       & \textbf{114} & 190 & 202 & \textbf{210} (32) \\
    LPWM & fp32                             & \textbf{24} & 21 & -- & \textbf{24} (1) \\
    \bottomrule
  \end{tabular}}
\end{table}

\paragraph{In the browser.} The interactive demo runs the air hockey model with WebGPU in fp32, with two policies playing each other. On an Apple M1~Max, a world model step takes 2.4\,ms and decoding a frame 2.3\,ms. Chrome runs the demo at 165 frames per second when the rate is not capped, and at the full 60\,Hz otherwise. Emulating the 8 GPU cores of a base M1 by scaling the work of every kernel, a step and a decode take 4.1 and 8.5\,ms, and Chrome reaches 64 to 71 frames per second without a cap. At 60\,Hz the simulation keeps its rate there and draws 94 to 100\% of the frames.

\section{Planning details}
\label{app:planning}

In this section, we provide the planner settings and evaluation protocol of the goal-conditioned planning experiment. All models plan with the same cross-entropy method: 300 candidate action sequences per iteration, the 30 best kept as elites, and 30 iterations, with one model step covering 5 raw actions. The search horizon is 5 model steps, the number of model steps to the goal. Candidates are scored by the mean squared error between the predicted latent after the last action and the latent of the goal image, and the mean of the elites after the last iteration is executed in full without replanning. Candidates are clipped to the action bounds of the environment, and every model observes three frames (10 and 5 raw actions before the start, and the start). For PushT and Cube, start and goal are taken from held-out trajectories of the LeWM datasets: the goal is the frame reached 25 raw actions after the start. On Reacher, the goal is a random fingertip position. Each task uses 150 cases, split into 3 disjoint groups of 50, and all models see the same cases. Success is checked once the plan is executed: on PushT, agent and block positions within 20\,px and block angle within 20$^\circ$ of the goal; on Cube, object position within 4\,cm; on Reacher, fingertip within 2.5\,cm of the target.

\paragraph{Planning models.} The planning models differ from the video-prediction models of \cref{app:implementation} in their input and time step: frames are $224\times224$, one model step covers 5 raw actions (one push on Granular), the history is $H=3$ steps, and clips have $T=6$ steps. The slot dimension, the dynamics architecture, $\lambda=1$, $\sigma=0.01$, the squared-error reconstruction loss, and the optimizer are unchanged. An epoch is 500 updates. \Cref{tab:app_planning_models} lists the remaining settings; the evaluated checkpoints were fixed before the results of \cref{tab:planning} were computed. LeWM has 18.0M parameters. Our DINO-WM uses a frozen DINOv2 ViT-S/14 (22.1M parameters) and a predictor with 19.6M trainable parameters, and is trained from RGB only for 10 epochs (100 on Granular) with batch size 32 and the learning rate of its released code, $5\times10^{-4}$.

\begin{table}[t]
  \centering
  \caption{\textbf{The planning models of \method.} Batch: total over all GPUs. Checkpoint: the epoch evaluated in \cref{tab:planning,tab:granular}.}
  \label{tab:app_planning_models}
  \small
  \setlength{\tabcolsep}{4pt}
  \resizebox{\linewidth}{!}{\begin{tabular}{@{}lcccccc@{}}
    \toprule
    Task & Slots $N$ & Parameters & Learning rate & Batch & Epochs & Checkpoint \\
    \midrule
    PushT    & 3 & 17.1M & $5\times10^{-4}$ & 256 & 800 & 618 \\
    Cube     & 4 & 17.4M & $10^{-3}$        & 128 & 800 & 491 \\
    Reacher  & 4 & 17.4M & $10^{-4}$        & 128 & 300 & 300 \\
    Granular & 6 & 18.0M & $10^{-4}$        & 128 & 300 & 300 \\
    \bottomrule
  \end{tabular}}
\end{table}

\paragraph{Spread over evaluation cases.} \Cref{tab:app_planning_spread} gives the number of successes in each of the three groups of 50 cases and the Wilson 95\% interval of every success rate in \cref{tab:planning}. The interval of \method is disjoint from those of both baselines on PushT and Reacher, and overlaps with that of DINO-WM on Cube. The spread is over evaluation cases.

\begin{table}[t]
  \centering
  \caption{\textbf{Spread of the planning results} of \cref{tab:planning}: successes in each group of 50 cases, and the Wilson 95\% interval of the success rate over the 150 cases (\%).}
  \label{tab:app_planning_spread}
  \small
  \setlength{\tabcolsep}{3pt}
  \resizebox{\linewidth}{!}{\begin{tabular}{@{}lcccccc@{}}
    \toprule
    & \multicolumn{2}{c}{PushT} & \multicolumn{2}{c}{Cube} & \multicolumn{2}{c}{Reacher} \\
    \cmidrule(lr){2-3}\cmidrule(lr){4-5}\cmidrule(lr){6-7}
    Model & Groups & 95\% interval & Groups & 95\% interval & Groups & 95\% interval \\
    \midrule
    LeWM          & 39 / 26 / 36 & 59.5--74.3 & 24 / 25 / 25 & 41.4--57.3 & 11 / 7 / 17  & 17.3--30.7 \\
    DINO-WM (RGB) & 36 / 33 / 29 & 57.4--72.5 & 29 / 30 / 30 & 51.3--66.9 & 25 / 19 / 23 & 36.9--52.7 \\
    \method       & 43 / 40 / 40 & 75.1--87.3 & 33 / 35 / 36 & 61.5--76.2 & 31 / 27 / 34 & 53.3--68.8 \\
    \bottomrule
  \end{tabular}}
\end{table}

\paragraph{Other scoring and controls.} \Cref{tab:planning} counts a case as solved only if the success test holds after the last action. Counting a case as solved if the test holds at any step of the execution gives 82.7, 72.7 and 63.3\% for \method on PushT, Cube and Reacher, 72.7, 51.3 and 24.0\% for LeWM, and 66.0, 65.3 and 50.7\% for DINO-WM. On Cube, 54 of the 150 goals are already satisfied at the start: with zero actions 58 cases (38.7\%) count as solved, and with uniformly random actions 40 (26.7\%). On the 96 cases in which the cube has to be moved, \method solves 54.2\%, DINO-WM 38.5\% and LeWM 21.9\%. On PushT and Reacher no case is solved at the start, and random actions solve 1 of the 150 Reacher cases.

\paragraph{Planning time.} \Cref{tab:app_planning_time} gives the time of one complete search (encoding the observation and the goal, the 30 CEM iterations, and returning the actions) in fp32 on one RTX~5090. \method and LeWM take about half a second for 25 actions, and our DINO-WM, which predicts a grid of patch features, about 40\,s.

\begin{table}[t]
  \centering
  \caption{\textbf{Time of one planning search} in seconds (median over 3 cases with 3 repetitions each, after one warm-up), fp32, one RTX~5090, the planner of \cref{tab:planning}.}
  \label{tab:app_planning_time}
  \small
  \setlength{\tabcolsep}{4pt}
  \begin{tabular}{@{}llccc@{}}
    \toprule
    Task & Actions & \method & LeWM & DINO-WM \\
    \midrule
    PushT   & 25 & 0.44 & 0.48 & 41.9 \\
    Cube    & 25 & 0.52 & 0.52 & 40.1 \\
    Reacher & 25 & 0.53 & 0.48 & 39.8 \\
    \bottomrule
  \end{tabular}
\end{table}

\paragraph{Planning before convergence.} \method does not need its full training schedule to plan well. \Cref{tab:plan_epochs} evaluates earlier checkpoints of the planning models with the protocol and the cases of \cref{tab:planning}. On PushT, the model is ahead of both baselines after 200 epochs, and within 2 points of its final success rate after 300. On Cube it is ahead of LeWM after 40 epochs and of DINO-WM after 80, and on Reacher it is ahead of both after 60.

\begin{table}[t]
  \centering
  \caption{\textbf{Planning success of earlier checkpoints} of \method, with the protocol and the 150 cases of \cref{tab:planning}. Bold: the checkpoint used in \cref{tab:planning}. For reference, LeWM reaches 67.3, 49.3 and 23.3\%, and DINO-WM 65.3, 59.3 and 44.7\%.}
  \label{tab:plan_epochs}
  \small
  \setlength{\tabcolsep}{3.5pt}
  \resizebox{\linewidth}{!}{\begin{tabular}{@{}lcccccc@{}}
    \toprule
    Task & \multicolumn{6}{c}{Training epochs: success rate (\%)} \\
    \midrule
    PushT   & 100: 58.0 & 200: 69.3 & 300: 80.0 & 400: 81.3 & \textbf{618: 82.0} & 800: 78.0 \\
    Cube    & 20: 42.7 & 40: 58.0 & 80: 61.3 & 100: 66.0 & 300: 68.7 & \textbf{491: 69.3} \\
    Reacher & 20: 6.7 & 40: 24.7 & 60: 59.3 & 100: 60.7 & 200: 61.3 & \textbf{300: 61.3} \\
    \bottomrule
  \end{tabular}}
\end{table}

\paragraph{Granular manipulation.} We use the Granular task of DINO-WM~\cite{zhou2024dinowm}, its simulation environment, and its released dataset: 1,000 episodes of 20 pushes, in which a pusher moves a pile of particles on a table, with the start and end point of a push as the action. The goal is to arrange the particles in a square drawn from the goal generator of the task. We split the episodes 900/100 and train \method (6 slots) and an RGB-only DINO-WM on the same 900 episodes, since no DINO-WM checkpoint is released for this task. Both models plan in closed loop with the same CEM (300 samples, 30 elites, 30 iterations): plan 5 pushes, execute them, observe, and replan, for 10 rounds and 50 pushes in total. The cost is the mean squared error between the last predicted latent and the latent of the goal image. We report the symmetric Chamfer distance between the final particles and the goal after the 50 pushes, on 10 start states from 7 episodes that are held out by both our split and the split of DINO-WM, and compare with random pushes from the same starts.

As shown in \cref{tab:granular}, both models bring the particles close to the goal, from a distance of 1.17 to 0.22 for \method and to 0.26 for DINO-WM, while random pushes do not reduce it. With 10 cases the difference between the two models is within the spread: \method ends closer to the goal in 6 of the 10 cases, and the paired difference is $0.043\pm0.054$ (standard error). Both models are close to their final distance after about 20 pushes. The stopping budget of the planner in the DINO-WM paper is not published, so this is a matched comparison on our split and budget and not a reproduction of the result reported there.

\begin{table}[t]
  \centering
  \caption{\textbf{Granular manipulation:} pushing particles into a square goal with MPC (replanning every 5 pushes). Chamfer distance to the goal after a fixed budget of 50 pushes, mean and standard error over 10 held-out start states from 7 episodes. DINO-WM is trained by us from RGB on the same training episodes as \method and evaluated on the same cases with the same budget.}
  \label{tab:granular}
  \small
  \setlength{\tabcolsep}{4pt}
  \begin{tabular}{@{}lc@{}}
    \toprule
    Model & Chamfer distance$\downarrow$ \\
    \midrule
    Initial state                             & 1.169 \\
    Random pushes                             & $1.199\pm0.175$ \\
    DINO-WM~\cite{zhou2024dinowm} (RGB)       & $0.262\pm0.038$ \\
    \midrule
    \method (ours)                            & $0.219\pm0.042$ \\
    \bottomrule
  \end{tabular}
\end{table}

\section{Behavior cloning}
\label{app:bc}

In this section, we provide the setup and full results of the behavior cloning experiment. We build on Patch Policy~\cite{zhou2026patchpolicy}, a Transformer policy with a VQ-BeT~\cite{lee2024vqbet} action head that reads frozen visual tokens from the last five frames. We replace its DINOv2 patch tokens ($256\times384$ per frame) with \method slots ($N\times256$ per frame) and keep the head, data, and evaluation unchanged. Following Patch Policy, we use PushT, BlockPush, and two-cube stacking (Cube), and report final coverage on PushT and the number of blocks placed (out of 2) on the others. We compare with generic pretrained encoders, DINOv2 and WebSSL~\cite{fan2025webssl}, and with DynaMo~\cite{cui2024dynamo}, which, like \method, is trained on in-domain data with a dynamics objective. Their numbers are from Patch Policy. For \method we select the checkpoint on 100 episodes and report results on 100 other held-out episodes.

As shown in \cref{tab:bc}, a few slots per frame (three on PushT, five on BlockPush) outperform 256 DINOv2 tokens on both tasks, and \method is well ahead of DynaMo, the other in-domain encoder, on all three tasks. It is behind the generic encoders on Cube.

\begin{table}[t]
  \centering
  \caption{\textbf{Behavior cloning with frozen visual backbones} and the same VQ-BeT policy. PushT: final coverage; BlockPush and Cube: blocks placed out of 2. $^\dagger$From Patch Policy~\cite{zhou2026patchpolicy}; $\pm$ where given.}
  \label{tab:bc}
  \small
  \setlength{\tabcolsep}{4pt}
  \resizebox{\linewidth}{!}{\begin{tabular}{@{}llccc@{}}
    \toprule
    Encoder & Pretraining & PushT (cov.)$\uparrow$ & BlockPush (obj.)$\uparrow$ & Cube (obj.)$\uparrow$ \\
    \midrule
    DINOv2~\cite{oquab2024dinov2}$^\dagger$  & generic   & 0.69\,\scriptsize{$\pm$0.01} & 1.20\,\scriptsize{$\pm$0.23} & 1.35\,\scriptsize{$\pm$0.03} \\
    WebSSL~\cite{fan2025webssl}$^\dagger$    & generic   & 0.68\,\scriptsize{$\pm$0.02} & 1.68\,\scriptsize{$\pm$0.15} & \textbf{1.68}\,\scriptsize{$\pm$0.02} \\
    DynaMo~\cite{cui2024dynamo}$^\dagger$    & in domain & 0.66 & 0.65 & 0.28 \\
    \midrule
    \method (ours)                                 & in domain & \textbf{0.714} & \textbf{1.73} & 0.77 \\
    \bottomrule
  \end{tabular}}
\end{table}

\section{Air-hockey policies: every save}
\label{app:rl_h2h}

In this section, we provide the details of the air hockey policies and every comparison between them.

\paragraph{Probes.} The puck probe is trained on detector labels and the mallet probe on recorded mallet telemetry. On held-out rallies, the puck probe on the latents of \method is within 0.24\,px of the detector on average (0.49\,px at the 95th percentile) and its mallet probe within 0.96\,mm of the telemetry (2.2\,mm at the 95th percentile). The probes on the IWS latents reach 0.47\,px and 2.19\,mm.

\paragraph{Rewards.} A goal gives $\pm1$. Holding the puck on one's own half for 15\,s, or letting it rest there for 4\,s, is a fault that costs $1/3$, and a puck that stalls in the center for 4\,s ends the rally and costs both players $1/3$. A puck that disappears anywhere other than a goal mouth costs a full goal to the player on whose half it was last seen, so a policy cannot score by making the puck vanish in the prediction. A rally lasts at most 20\,s.

\paragraph{Policy inputs, shaping, and PPO settings.} A policy observes the latents of the last 4 frames (for \method, $4\times4\times256$ values) and four scalars: a one-hot code of the side it plays, and the two timers of the referee for a puck resting in the centre and for possession. During training, two potential-based shaping terms are added to the reward above: the progress of the puck toward the opponent's goal (weight 0.5) and the distance of the mallet to a puck on its own half (weight 1.0). Both are annealed during training and are still at about two thirds of their initial weight after 32M steps. All matches, in imagination and in the simulator, are judged with the unshaped reward. PPO collects 6 decisions from each of the 4,096 rallies per iteration (98,304 frames) and takes 5 epochs of 4 minibatches with a clipping range of 0.2, a learning rate of $10^{-3}$, and policy and value networks of width 512.

\paragraph{Training time.} Training times are GPU time on RTX~5090s, measured from the first to the last PPO iteration. \method trains on one GPU: 29\,s, 56\,s, 1.9\,min and 3.7\,min to reach 4M, 8M, 16M and 32M steps. IWS trains on two GPUs, where its speed scales with the number of GPUs, and we count both: 2.1, 4.2, 8.4 and 15.6\,h (7.8\,h of wall-clock time for the 32M steps). Other jobs shared its GPUs during part of the run; from its median iteration time, an undisturbed run would take 13.7 GPU hours. The three earlier saves, at 0.5, 1 and 2M steps, take 4.0, 7.5 and 14.4\,s in \method and 0.21, 0.42 and 0.98 GPU hours in IWS.

\paragraph{Every save.} \Cref{tab:app_rl_h2h} lists every head-to-head comparison in imagination at the seven matched saves, including a third policy trained in a physics simulator. This policy is trained in a MuJoCo Warp~\cite{todorov2012mujoco,mujocowarp2025} simulation of the table (puck speed capped at 0.95\,m/s), where 32M steps take 39\,s. Since a simulator has no latents, it observes the true state; inside the world models it reads the probe readouts and the possession clock instead. The simulator also serves as a third judge, rendering its frames with the look of the real camera. Neither world model policy beats the simulator policy, which sees the true state and wins clearly inside its own simulator. Inside the world models, the \method policy comes close to it, while the IWS policy is behind in every environment. \Cref{tab:app_rl_win} gives the win and tie rates at 32M steps. On the real table, the \method policy and the simulator policy win 10 of 20 games each at 32M steps, and the simulator policy wins 11 of 20 at 16M. The main text compares the \method and IWS policies on the real table from 4M steps on. The earlier saves have mostly learned to defend and not yet to attack, and most of their games stall; against the IWS policy trained for 32M steps, the \method policy wins 9 of 20 games at 1M steps and 14 of 20 at 2M. The saves sit on the PPO iteration boundaries (98,304 steps each) nearest 0.5, 1, 2, 4, 8, 16 and 32M steps, the same in every run. Most games in the world model judges end at the time limit without a goal (at 32M, 163 of 200 for \method vs.\ IWS judged in \method), so the margins are small. The margin is a difference in reward, so it also contains the fault and stall penalties and is not fixed by the win and tie rates alone.

\begin{table*}[h]
  \centering
  \caption{\textbf{Every head-to-head comparison} between the PPO policies trained in \method, IWS and the simulator: margin of the first policy with 95\% interval, judged inside each environment, at matched environment steps. 200 games for \method vs.\ IWS and \method vs.\ simulator judged in \method and in the simulator; 50 games otherwise.}
  \label{tab:app_rl_h2h}
  \small
  \setlength{\tabcolsep}{4pt}
  \resizebox{\linewidth}{!}{\begin{tabular}{@{}lccccccccc@{}}
    \toprule
    & \multicolumn{3}{c}{\method vs.\ IWS} & \multicolumn{3}{c}{\method vs.\ simulator} & \multicolumn{3}{c}{IWS vs.\ simulator} \\
    \cmidrule(lr){2-4}\cmidrule(lr){5-7}\cmidrule(lr){8-10}
    Steps & in \method & in IWS & in simulator & in \method & in IWS & in simulator & in \method & in IWS & in simulator \\
    \midrule
    0.49M & $+0.01_{\pm0.09}$ & $+0.04_{\pm0.24}$ & ${-}0.17_{\pm0.12}$ & ${-}0.06_{\pm0.08}$ & ${-}0.15_{\pm0.26}$ & ${-}0.01_{\pm0.13}$ & ${-}0.04_{\pm0.14}$ & ${-}0.08_{\pm0.28}$ & ${-}0.17_{\pm0.22}$ \\
    0.98M & ${-}0.01_{\pm0.08}$ & $+0.05_{\pm0.26}$ & $+0.13_{\pm0.12}$ & ${-}0.14_{\pm0.08}$ & ${-}0.11_{\pm0.17}$ & ${-}0.04_{\pm0.09}$ & ${-}0.14_{\pm0.17}$ & ${-}0.30_{\pm0.24}$ & ${-}0.26_{\pm0.24}$ \\
    1.97M & $\phantom{+}0.00_{\pm0.10}$ & ${-}0.04_{\pm0.09}$ & $+0.35_{\pm0.18}$ & ${-}0.21_{\pm0.07}$ & ${-}0.10_{\pm0.14}$ & ${-}0.54_{\pm0.12}$ & ${-}0.32_{\pm0.19}$ & ${-}0.35_{\pm0.24}$ & ${-}0.69_{\pm0.26}$ \\
    4.03M & $+0.36_{\pm0.12}$ & $+0.23_{\pm0.23}$ & $+0.50_{\pm0.20}$ & ${-}0.04_{\pm0.04}$ & ${-}0.05_{\pm0.12}$ & ${-}0.38_{\pm0.11}$ & ${-}0.64_{\pm0.25}$ & ${-}0.70_{\pm0.26}$ & ${-}1.41_{\pm0.25}$ \\
    7.96M & $+0.57_{\pm0.13}$ & $+0.13_{\pm0.27}$ & $+0.89_{\pm0.19}$ & $+0.02_{\pm0.03}$ & ${-}0.03_{\pm0.07}$ & ${-}0.19_{\pm0.09}$ & ${-}0.65_{\pm0.25}$ & ${-}0.31_{\pm0.24}$ & ${-}0.80_{\pm0.27}$ \\
    16.02M & $+0.47_{\pm0.12}$ & $+0.14_{\pm0.24}$ & $+0.46_{\pm0.16}$ & ${-}0.01_{\pm0.06}$ & ${-}0.09_{\pm0.11}$ & ${-}0.39_{\pm0.13}$ & ${-}0.12_{\pm0.15}$ & ${-}0.11_{\pm0.17}$ & ${-}0.93_{\pm0.30}$ \\
    32.05M & $+0.21_{\pm0.09}$ & $+0.09_{\pm0.15}$ & $+0.52_{\pm0.16}$ & ${-}0.11_{\pm0.07}$ & ${-}0.14_{\pm0.18}$ & ${-}0.63_{\pm0.13}$ & ${-}0.12_{\pm0.15}$ & ${-}0.25_{\pm0.21}$ & ${-}0.77_{\pm0.27}$ \\
    \bottomrule
  \end{tabular}}
\end{table*}

\begin{table}[h]
  \centering
  \caption{\textbf{Win and tie rates} at 32M steps for the games of \cref{tab:app_rl_h2h}. Win: share of decided games won by the first policy (\%; bold above 50\%). Tie: share of all games that are not decided, \ie, without a goal or a vanished puck charged to a player.}
  \label{tab:app_rl_win}
  \small
  \setlength{\tabcolsep}{4pt}
  \resizebox{\linewidth}{!}{\begin{tabular}{@{}lcccccc@{}}
    \toprule
    & \multicolumn{2}{c}{Judged in \method} & \multicolumn{2}{c}{Judged in IWS} & \multicolumn{2}{c}{Judged in simulator} \\
    \cmidrule(lr){2-3}\cmidrule(lr){4-5}\cmidrule(lr){6-7}
    Policies (first vs.\ second) & Win & Tie & Win & Tie & Win & Tie \\
    \midrule
    \method vs.\ IWS        & \textbf{92.0} & 87.5 & \textbf{66.7} & 82.0 & \textbf{82.5} & 60.0 \\
    \method vs.\ simulator  & \phantom{0}9.1 & 94.5 & 11.1 & 82.0 & \phantom{0}1.6 & 68.5 \\
    IWS vs.\ simulator      & 20.0 & 90.0 & \phantom{0}9.1 & 78.0 & \phantom{0}0.0 & 62.0 \\
    \bottomrule
  \end{tabular}}
\end{table}

\paragraph{What decides the imagined games.} At 32M steps, 163 of the 200 games between the \method and IWS policies judged in \method end at the time limit. In the others, the \method policy scores 20 goals and the IWS policy 2, and the IWS policy is charged 11 possession faults and 3 vanished pucks, the \method policy none. Of the 50 games judged in IWS, 40 end at the time limit, with 2 goals to 0 and 3 and 4 vanished pucks charged to the two policies. In the simulator, 72 of 200 games end at the time limit, with 66 goals to 14 and no vanished puck. The win and tie rates of \cref{tab:app_rl_win} count a vanished puck that is charged to a player as a decided game, like a goal.

\paragraph{Simulator.} The simulated table has the dimensions of the real playing area ($0.746\times0.417$\,m), with constants fitted to the recorded rallies: a viscous drag of 0.119\,s$^{-1}$ from 5,596 free slides of the puck, a restitution of 0.69 from 1,350 wall bounces, and of 0.70 from 890 mallet strikes. The puck speed is capped at 0.95\,m/s, the speed of the fastest of 6,175 recorded mallet hits (0.945\,m/s); the 99th percentile of the puck speed in the recordings is 0.71\,m/s.

\paragraph{Deployment on the real table.} An overhead camera at 60\,Hz is cropped to the table region. Perception and the two policies together take 11\,ms per frame (median). The policies were trained without a model of the arms. On the robots, their targets are tracked by a Cartesian controller with an acceleration limit of 3.5\,m/s$^2$ and a margin of 5\,cm to the back wall, and the mean action of each policy is used. Goals are recorded by the operator. \Cref{tab:app_rl_real_sides} splits every real matchup by the side on which the \method policy plays, 10 games each, and gives the two-sided binomial $p$-value of the total against an even match.

\begin{table}[t]
  \centering
  \caption{\textbf{Real-table games by side.} Games won by the \method policy out of 10 when it controls the left and the right arm, the total out of 20, and the two-sided binomial $p$-value of the total. The first nine rows are the matchups of \cref{tab:rl_real} and the two earlier saves.}
  \label{tab:app_rl_real_sides}
  \small
  \setlength{\tabcolsep}{4pt}
  \resizebox{\linewidth}{!}{\begin{tabular}{@{}llcccc@{}}
    \toprule
    \method policy & Opponent & Left & Right & Total & $p$ \\
    \midrule
    32M & IWS, 32M & 10 & 9 & 19 & $4\times10^{-5}$ \\
    16M & IWS, 32M & 9 & 9 & 18 & $4\times10^{-4}$ \\
    8M  & IWS, 32M & 9 & 8 & 17 & 0.003 \\
    4M  & IWS, 32M & 9 & 9 & 18 & $4\times10^{-4}$ \\
    2M  & IWS, 32M & 6 & 8 & 14 & 0.12 \\
    1M  & IWS, 32M & 4 & 5 & 9  & 0.82 \\
    16M & IWS, 16M & 7 & 8 & 15 & 0.041 \\
    8M  & IWS, 8M  & 7 & 8 & 15 & 0.041 \\
    4M  & IWS, 4M  & 7 & 9 & 16 & 0.012 \\
    \midrule
    32M & simulator, 32M & 3 & 7 & 10 & 1.0 \\
    16M & simulator, 16M & 3 & 6 & 9  & 0.82 \\
    \bottomrule
  \end{tabular}}
\end{table}

\section{Real-time planner}
\label{app:realtime}

In this section, we provide the details of the planner of \cref{sec:realtime}. It searches in the latent space of \method and uses no policy, value function, referee, or reward.

\paragraph{Goal.} The goal is given by examples: the latents of recorded frames in which the puck enters the opponent's goal. The 400 training rallies of the policies contain 87 such events for the left goal and 141 for the right, and we keep 512 latents for each goal. We fit a diagonal Gaussian to these latents and use its negative log-likelihood as the distance of an imagined frame to the goal, over the 256 latent dimensions that are most informative about the goal. Almost all of them belong to the puck slot, although the planner is never told which slot holds the puck.

\paragraph{Search.} At every decision (15\,Hz) the planner runs CEM with $K=64$ action sequences of 10 decisions ($F=40$ frames), $R=2$ rounds, 8 elites, and an initial standard deviation of 0.3. A sequence is parameterized by 4 knots. Its cost is the mean distance to the goal over the imagined frames. The opponent is assumed to hold its mallet still, and only the first action of the plan is executed before the next search.

\paragraph{Latency.} \Cref{eq:plan_time} estimates 44\,ms from the throughput of the dynamics alone. Measured end to end on an otherwise idle RTX~5090, a search takes 57.6\,ms (median over 600 decisions), and 60.0\,ms including the link to the robot computer (65.0\,ms at most), so every plan arrives within one decision of 67\,ms. In the real-table matches of \cref{sec:realtime}, the search ran on a remote workstation whose GPU also ran perception. There a search took about 72\,ms, and a plan was applied two decisions (133\,ms) after the frame it was computed from.

\paragraph{Design choices.} \Cref{tab:app_planner} compares variants of the planner against the \method policy trained for 32M steps, in imagination. Scoring a sequence by its closest frame to the goal loses clearly. Averaging the distance over the horizon makes the planner even with the policy, and restricting the distance to the 256 most informative dimensions puts it ahead. These variants include a second term that keeps the puck away from the planner's own goal: the same distance to the latents of the puck entering that goal, subtracted with a weight of 1 or 1.5. Without this term the planner is behind the policy again. Longer horizons or more rounds, which need two decisions per search, lose 0.2 to 0.5 per game. Against the IWS policy trained for 32M steps, the planner with the avoidance term has a margin of $+0.32$ over 50 games (7 goals to 2). The real-table matches of \cref{sec:realtime} use the variant without the avoidance term. Playing the left arm in all 20 games of each match, it wins 15 against the IWS policy and 4 against the \method policy.

\begin{table}[t]
  \centering
  \caption{\textbf{Variants of the real-time planner} against the \method policy at 32M steps, judged in \method: margin of the planner per game and goals scored by the planner and by the policy. Each row changes the row above as stated; the last row removes the avoidance term from the row above it.}
  \label{tab:app_planner}
  \small
  \setlength{\tabcolsep}{4pt}
  \resizebox{\linewidth}{!}{\begin{tabular}{@{}lccc@{}}
    \toprule
    Planner & Games & Margin & Goals \\
    \midrule
    Closest frame to the goal, all dimensions, avoidance 1 & 50  & $-0.46$ & 6--17 \\
    \quad + mean over the horizon                            & 200 & $\phantom{+}0.00$ & 28--27 \\
    \quad + 256 goal dimensions                              & 300 & $+0.20$ & 58--30 \\
    \quad + 4 knots, avoidance 1.5                           & 200 & $+0.16$ & 33--18 \\
    \quad without avoidance (used on the real table)         & 50  & $-0.28$ & 4--11 \\
    \bottomrule
  \end{tabular}}
\end{table}

\section{Videos}
\label{app:videos}

Videos of open-loop rollouts, following the protocol of \cref{tab:iws}, are available on the project page. Each video shows the real recording next to the predictions of \method, LPWM, and IWS for one validation episode: (1) a 20\,s rally on the real air hockey table, predicted from the first frames and the mallet actions; and (2) T-Pushing, (3) Rope Routing, and (4) Mug Grasping, each predicted from a single real frame and the recorded actions.

\section{3D world modeling}
\label{app:3d}

In this section, we provide the setup of the 3D experiments of \cref{sec:3d}.

\paragraph{Data.} We use the four tasks released with the 3D World Simulator~\cite{wang2026hybrid}: cloth, T-Pushing, assembly, and box packing, with the train and validation splits of the release. Two robot arms are controlled by a 14-D Cartesian action. Each frame is a voxel grid of occupancy and color: $128\times64\times128$ voxels for cloth, the same number ($64\times128\times128$) for box packing, and half as many for T-Pushing ($32\times128\times128$) and assembly ($128\times32\times128$). The image and depth losses use the recorded cameras of each task (five for cloth, four otherwise).

\paragraph{Architecture.} The encoder has four 3D convolutional layers with $3\times3\times3$ kernels, 32, 64, 64, and 64 channels, and strides 2, 2, 2, and 1, giving 2,048 tokens of dimension 64 on the cloth grid. Slot Attention, the projection onto the hypersphere, and the dynamics are those of the 2D model (\cref{app:implementation}): $N=4$ slots of dimension $D=256$, a history of $H=4$ steps, 7 Transformer layers of width 384, and slot-routed FiLM. Each slot is broadcast onto an $8\times4\times8$ grid and upsampled by residual stages of 128, 64, 32, and 16 channels to its own occupancy logit, color, and alpha logit; the slots are blended as in \cref{eq:decoder}. The image head maps the decoder features at every occupied voxel to 16 anisotropic Gaussians with an MLP of width 1024. The Gaussians are rasterized with the room of the dataset scan behind them, whose colors are learned with the head. The cloth model has 28.4M parameters: 13.9M in the dynamics, 9.4M in the image head, 3.6M in the decoder, 1.0M in Slot Attention, and 0.3M in the encoder.

\paragraph{Training.} The voxel loss is a cross-entropy on occupancy, with occupied voxels weighted $8\times$ and voxels of the annotated object weighted higher still, plus a color error on occupied voxels. The image loss is that of \cite{wang2026hybrid}, an L1 error plus 0.5 DSSIM plus LPIPS on one recorded camera per clip, and the depth loss is an L1 error on the rendered depth with weight 0.5, the ratio of \cite{wang2026hybrid}. The consistency loss has $\lambda=1$ and covers two predicted steps. We train on clips of 20 frames, decode 10 frames per clip, and use 8 clips per update on two B200 GPUs, with AdamW at learning rate $10^{-3}$, 2,000 warm-up steps, weight decay 0.005, and bfloat16. The image head is trained alone from epoch 5 and jointly with the rest of the model from epoch 10. A run has 120 epochs of 500 updates. The cloth, T-Pushing, and assembly models then train for 120 more epochs from their final checkpoint, at $0.3\times$ the learning rates and with the image loss from the start, which takes 15 to 26 hours.

\paragraph{Evaluation.} Both models encode the real frames up to frame 8 of each validation episode and are rolled out open loop for 200 steps with the recorded actions. Every 10 steps, we compute PSNR and LPIPS (VGG) over the valid pixels of each recorded camera, Abs Rel and $\delta<1.25$ of the depth rendered from the predicted Gaussians alone at each depth camera, and the Chamfer distance between the Gaussian centers and 50,000 points of the observed point cloud. For \cite{wang2026hybrid}, we use the released model of each task, its own code to compute latents, and every Gaussian of its head, drawn over the scanned room with the per-camera color correction of the release at unit exposure. Throughput (\cref{tab:3d_speed}) is measured on one RTX~5090 in bf16 at the best batch size of each model, on the cloth models.

\section{Limitations}
\label{app:limitations}

We discuss the main limitations of \method. First, long rollouts remain stable and plausible, but not exact: on air hockey, the predicted rally departs from the real one after a missed bounce (\cref{app:puck}). Second, the number of slots is fixed per task, and a slot does not always hold exactly one object (\cref{tab:arm}). Third, at matched training only the unit-norm constraint has a large effect on frame-averaged metrics (\cref{app:ablations}). Finally, the reported policy training times exclude training of the world models and of the probes, for \method and IWS alike, and the probes require a puck detector and mallet telemetry for labels.{} On 3D scenes, the dense latent of \cite{wang2026hybrid} still gives more accurate depth on three of the four tasks and a lower scene Chamfer distance on all four (\cref{tab:3d}).%

\section{Broader impact}
\label{app:impact}

\method is a world model for robot learning: it lets agents plan and train in imagination instead of on real hardware, which reduces wear, cost, and the risk of unsafe trials. Its small size and speed make such training possible on a single consumer GPU, which lowers the barrier for groups with limited compute. As with any learned simulator, policies trained inside \method inherit its errors. A world model that is accurate on frame metrics can still mispredict contacts or rare events, so policies trained in it should be validated on the real system with appropriate safeguards before deployment. The model is trained on robot recordings of tabletop manipulation and air hockey and does not involve people or personal data.

%% file: figures/slots_tikz.tex
\begin{tikzpicture}[x=1cm,y=1cm,font=\footnotesize]
\definecolor{ink}{RGB}{45,52,64} \definecolor{soft}{RGB}{115,123,135} \definecolor{rail}{RGB}{232,235,240}
\definecolor{sA}{RGB}{230,126,34} \definecolor{sB}{RGB}{41,128,185} \definecolor{sC}{RGB}{142,68,173} \definecolor{sD}{RGB}{127,140,141}
\def\w{4.04}\def\h{2.2725}
\node[inner sep=0,anchor=north west] (a) at (0,0) {\includegraphics[width=\w cm]{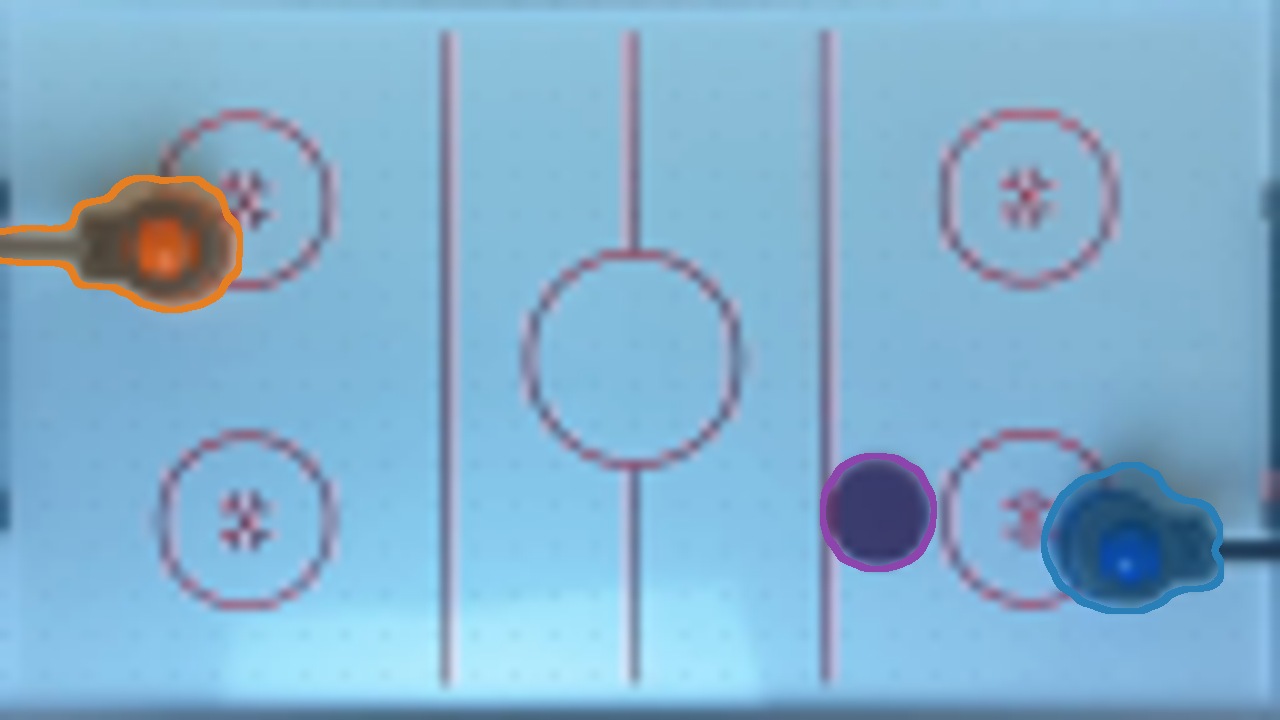}};
\node[inner sep=0,anchor=north west] (b) at (\w+0.10,0) {\includegraphics[width=\w cm]{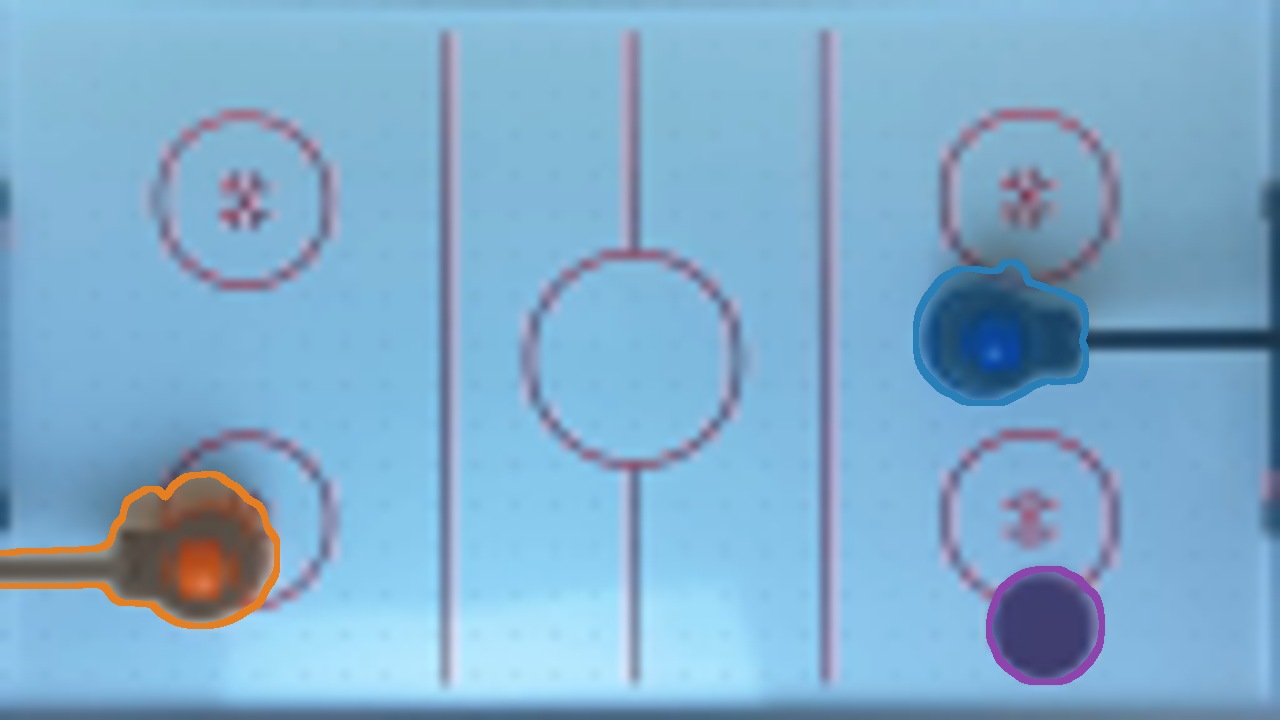}};
\node[anchor=north west,fill=white,fill opacity=0.82,text opacity=1,inner sep=1.6pt,rounded corners=1.5pt,text=ink,font=\scriptsize] at (0.07,-0.07) {3.3\,s};
\node[anchor=north west,fill=white,fill opacity=0.82,text opacity=1,inner sep=1.6pt,rounded corners=1.5pt,text=ink,font=\scriptsize] at (\w+0.17,-0.07) {11.7\,s};
\def\xl{1.78}\def\cw{1.615}\def\bw{0.98}
\node[text=soft,anchor=west,font=\scriptsize,text height=1.3ex,text depth=0.4ex] at (0,-\h-0.26) {action of the};
\foreach \i/\c/\t in {0/sA/orange mallet,1/sC/puck,2/sB/blue mallet,3/sD/table}
  \node[text=ink,anchor=west,font=\scriptsize,text height=1.3ex,text depth=0.4ex] at ({\xl+\i*\cw},-\h-0.26) {\tikz[baseline=-0.6ex]\fill[\c] (0,0) circle (1.6pt);\,\t};
\newcommand{\sbar}[5]{%
  \fill[rail,rounded corners=1pt] ({\xl+#1*\cw},{#2-0.07}) rectangle ++(\bw,0.14);
  \fill[#4,rounded corners=1pt] ({\xl+#1*\cw},{#2-0.07}) rectangle ++({\bw*#3},0.14);
  \node[text=ink,anchor=west,font=\scriptsize,inner sep=1pt] at ({\xl+#1*\cw+\bw+0.03},{#2}) {#5};}
\def\ya{-\h-0.62}\def\yb{-\h-0.95}
\node[text=ink,anchor=west,font=\scriptsize] at (0,\ya) {\tikz[baseline=-0.6ex]\fill[sA] (0,0) circle (1.6pt);\,orange robot};
\node[text=ink,anchor=west,font=\scriptsize] at (0,\yb) {\tikz[baseline=-0.6ex]\fill[sB] (0,0) circle (1.6pt);\,blue robot};
\sbar{0}{\ya}{1.00}{sA}{1.00}\sbar{1}{\ya}{0.14}{sC}{.14}\sbar{2}{\ya}{0.10}{sB}{.10}\sbar{3}{\ya}{0.17}{sD}{.17}
\sbar{0}{\yb}{0.11}{sA}{.11}\sbar{1}{\yb}{0.15}{sC}{.15}\sbar{2}{\yb}{0.81}{sB}{.81}\sbar{3}{\yb}{0.63}{sD}{.63}
\useasboundingbox (0,{-\h-1.12}) rectangle (2*\w+0.10,0);
\end{tikzpicture}